\documentclass{article}

 \usepackage[preprint]{neurips_2026}

\usepackage[utf8]{inputenc} 
\usepackage[T1]{fontenc}    
\usepackage{hyperref}       
\usepackage{url}            
\usepackage{booktabs}       
\usepackage{amsfonts}       
\usepackage{nicefrac}       
\usepackage{xcolor}         
\usepackage{amsmath} 
\usepackage{amssymb}
\usepackage{algorithm}
\usepackage{algorithmic}
\usepackage{graphicx} 
\usepackage{subcaption}
\graphicspath{/images} 
\usepackage{caption} 

\title{On Unifying Biophysical Neuronal Dynamics, Predictive Coding, and Thousand Brains Theory for Neuromorphic Systems}

\author{%
  Rafiad Sadat Shahir, Md. Golam Rabiul Alam\\
  Department of Computer Science and Engineering\\
  BRAC University\\
  \texttt{\{rafiad.shahir,rabiul.alam\}@bracu.ac.bd } \\
}

\begin{document}

\maketitle

\begin{abstract}
  Neuromorphic computing seeks to reduce the costs of computation and data transfer in artificial intelligence by leveraging biological principles such as neuronal dynamics, local learning mechanisms, and parallel network architectures. However, many existing learning approaches for neuromorphic neural networks rely on simplified neuronal models, surrogate gradient approximations, or non-local error propagation mechanisms. The study introduces an exploratory brain-inspired neural architecture that unifies Hodgkin-Huxley neuronal dynamics, synaptic transmission kinetics, predictive coding, and a multi-column architecture inspired by the Thousand Brains Theory. Information is represented through continuous synaptic state variables, while synaptic weights are updated using layer-local prediction energies. By computing gradients through the discretized neuronal and synaptic dynamics, the proposed approach avoids the need for surrogate gradient approximations of spike-threshold functions. Simulations of individual neurons and neuron pairs demonstrate characteristic neuronal excitability and conductance based synaptic transmission. The framework is further evaluated on classification problems using both single-column and multi-column configurations, demonstrating its ability to learn across different network architectures. These results offer an initial proof of principle for integrating biophysically grounded neuronal dynamics, predictive coding based learning, and multi-column organization within a unified computational framework.
\end{abstract}

\section{Introduction}
Artificial intelligence is increasingly constrained by the computational and energy costs of training and deploying large neural networks. Although advances in model design and hardware have expanded the capabilities of modern AI, these gains often come at substantial computational expense~\citep{str20}. A significant fraction of this cost arises not from computation itself, but from moving data between memory and processing units in conventional Von Neumann architectures~\citep{hor14}. Neuromorphic computing addresses this limitation by drawing inspiration from the architectural and computational principles of biological nervous systems, including the co-location of memory and computation, and communication through sparse, event-driven spikes~\citep{mea90}. These principles have motivated a diverse range of analog, digital, and mixed-signal platforms, including BrainScaleS~\citep{peh22}, TrueNorth~\citep{ako15}, and Neurogrid~\citep{ben14}. Yet, realizing the potential of neuromorphic hardware requires learning and inference mechanisms that make effective use of their computational organization.

The choice of neuronal dynamics is a fundamental design decision in neuromorphic systems. The neuron model determines the evolution of neural activity, representation of information, and required computational resources and implements neuronal behavior. Integrate-and-fire models are widely used in digital neuromorphic systems, as their relative simplicity enables streamlined simulation and hardware implementation~\citep{bur06}. The Hodgkin–Huxley (HH) model, which incorporates Markovian voltage-dependent channel-gating dynamics, describes neuronal activity through sodium and potassium conductances, together with a leak conductance, and provides a biophysically grounded account of action potential generation~\citep{hod52}. Their richer dynamics can support a broader range of firing behaviors than those captured by basic integrate-and-fire models~\citep{izh04}.

Beyond intrinsic neuronal dynamics, synaptic modeling is another important aspect of biologically inspired neural systems. Synaptic transmission is commonly represented using computationally efficient current based or conductance based formulations to approximate the temporal evolution of postsynaptic responses. In contrast, the kinetic synaptic model introduced by \citet{des94} provides a more mechanistic alternative to simplified synaptic formulations by describing synaptic transmission through the interactions between neurotransmitters and postsynaptic receptors. By capturing the binding and unbinding of neurotransmitters to postsynaptic receptors, the model provides a biologically motivated representation of the temporal evolution of synaptic conductances, complementing conductance based neuronal models.

Although increasingly detailed neuronal and synaptic models capture important aspects of biological neural computation, developing learning mechanisms that are equally consistent with biological principles remains a significant challenge. In practice, many spiking neural network (SNN) learning methods continue to rely on techniques adapted from conventional deep learning. In particular, SNNs are frequently trained by converting previously trained conventional neural networks into spiking equivalents or by employing surrogate gradient methods to approximate gradients through nondifferentiable spike generation functions~\citep{pfe18}. Many such approaches retain a dependence on backpropagation~\citep{rum86}, which can introduce substantial communication and coordination requirements in neuromorphic systems. Specifically, backpropagation propagates error signals backward through a network and typically relies on a backward pathway associated with the forward weights, giving rise to the weight transport problem~\citep{cri89}. This motivates the investigation of learning frameworks that integrate naturally with distributed, locally connected architectures rather than relying exclusively on globally coordinated optimization.

Predictive Coding (PC) offers a principled approach to the problem. Within this paradigm, neural systems are understood as generative models that predict incoming signals and reduce discrepancies between predictions and observations. These discrepancies, termed prediction errors, guide changes in neural activity and synaptic parameters, providing a potential alternative to conventional backpropagation-based learning procedures~\citep{rao99}. Moreover, PC can give rise to synaptic learning rules expressed in terms of neuronal activities and prediction errors, quantities that are available locally at individual synapses. Despite this potential, incorporating PC learning principles into models with biophysically detailed neuronal dynamics has received comparatively limited attention.

Beyond neuronal dynamics and learning mechanisms, the organization of neural networks is another important consideration in neuromorphic computing. The Thousand Brains Theory (TBT) builds on the proposal of \citet{mou97} that the neocortex consists of semi-independent cortical columns. The theory suggests that multiple columns independently learn models of objects and contribute to a shared representation through lateral interactions~\citep{haw21}. This organizational principle has also been explored in computational architectures~\citep{lea26}. Although software implementations do not directly establish the efficiency of corresponding neuromorphic hardware, this modular organization provides a relevant perspective on distributed neural computation. In particular, the ability of individual modules to maintain their own learned representations while exchanging information with other modules offers a potential basis for organizing computation across multi-core neuromorphic systems.

In this study, we propose a neuromorphic neural system that combines Hodgkin–Huxley dynamics for neuronal state evolution, the Destexhe kinetic synaptic model for synaptic transmission, predictive coding for learning, and a Thousand Brains Theory-inspired organization of parallel networks interconnected through lateral connections. The integration provides a computational framework for examining the interplay of these brain-inspired principles within a unified neural system. From a neuromorphic computing perspective, the proposed architecture incorporates principles of local computation, parallel processing, and sparse, event-driven communication, while leaving the evaluation of hardware level implementation beyond the scope of the study.

\section{Theoretical Study}
\providecommand{\nc}{\mathbf{C}}
\providecommand{\nl}{\mathbf{L}}

\providecommand{\vrest}{\mathbf{V}_{\mathrm{rest}}}
\providecommand{\isyn}{I_{\mathrm{syn}}}
\providecommand{\iion}{I_{\mathrm{ion}}}
\providecommand{\vmem}{V}
\providecommand{\cm}{\mathbf{C}_{\mathrm{m}}}
\providecommand{\ena}{\mathbf{E}_{\mathrm{Na}}}
\providecommand{\ek}{\mathbf{E}_{\mathrm{K}}}
\providecommand{\el}{\mathbf{E}_{\mathrm{L}}}
\providecommand{\gna}{\mathbf{G}_{\mathrm{Na}}}
\providecommand{\gk}{\mathbf{G}_{\mathrm{K}}}
\providecommand{\gl}{\mathbf{G}_{\mathrm{L}}}
\providecommand{\hh}{\mathcal{H}}

\providecommand{\vpre}{V_{\mathrm{pre}}}
\providecommand{\vp}{\mathbf{V}_{\mathrm{p}}}
\providecommand{\kp}{\mathbf{K}_{\mathrm{p}}}
\providecommand{\tmax}{\mathbf{T}_{\mathrm{max}}}
\providecommand{\trn}{\mathcal{T}}
\providecommand{\ks}{\mathcal{K}}
\providecommand{\gsyn}{G}
\providecommand{\erev}{\mathbf{E}_{\mathrm{rev}}}
\providecommand{\tsim}{\mathbf{T}_{\mathrm{sim}}}
\providecommand{\nts}{\mathbf{N}_{\mathrm{ts}}}

\providecommand{\hh}{\mathcal{H}}
\providecommand{\ks}{\mathcal{K}}

\providecommand{\eng}{\mathcal{F}}
\providecommand{\ind}{\mathbb{I}}

\subsection{Architecture}
The proposed architecture consists of $\nc$ parallel processing columns, inspired by the organizational principles of the Thousand Brains Theory (TBT). Each column comprises multiple layers of neurons arranged hierarchically. All columns receive the same encoded input, while their feedforward weights are initialized independently. This independent initialization allows the columns to learn potentially distinct and complementary representations of the shared stimulus.

\begin{figure}[t]
    \centering
    \IfFileExists{images/diag_arch.pdf}{%
        \includegraphics[width=\linewidth]{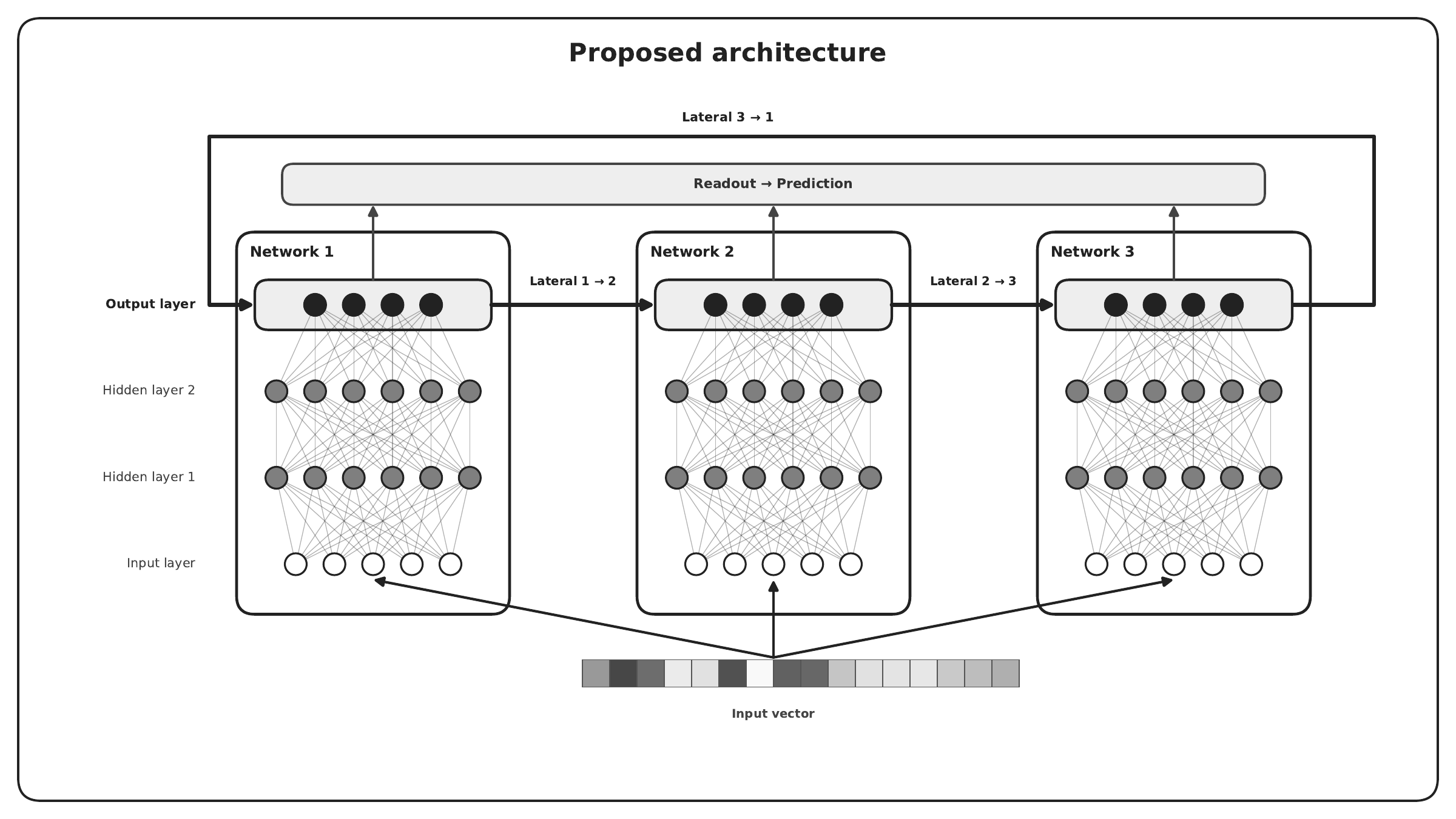}%
    }{%
        \fbox{\parbox{0.88\linewidth}{\centering
            Architecture diagram placeholder.\\
            Add the file \texttt{images/diag\_arch.pdf} to display the figure.}}%
    }
    \caption{Schematic of the proposed architecture, comprising parallel processing columns with feedforward connections within each column and lateral connections between their output layers.}
    \label{diag_arch}
\end{figure}

Within each column, information propagates through the feedforward connections between successive layers. The input and hidden layers operate independently across columns, with no direct inter-column communication. Lateral interactions are introduced exclusively at the output level through directed connections arranged in a ring topology, as illustrated in figure~\ref{diag_arch}. Let $\mathcal{P}(c)$ denote the index of the column providing lateral input to column $c$. For $\nc>1$, the predecessor relationship is defined as
\begin{equation}
    \mathcal{P}(c)
    = \big((c-2)\bmod \nc\big)+1,
    \qquad 1\leq c\leq\nc
    \label{eq_tbtlat}
\end{equation}
This definition establishes a cyclic connectivity pattern in which each output column receives lateral input from its immediate predecessor, with the last column providing input to the first. When $\nc=1$, lateral connections are omitted, and the column operates independently.

The incorporation of TBT principles is therefore architectural rather than a complete implementation of the theory. Moreover, the design provides a framework for investigating the influence of columnar organization and inter-column communication on hierarchical neural computation and learning.

\subsection{Neuronal Dynamics}
\label{sec_infer}
\subsubsection{Hodgkin-Huxley Neuron}
Each neuron is modeled as a single-compartment Hodgkin-Huxley (HH) unit~\citep{hod52}. Its membrane potential, $\vmem$, follows
\begin{equation}
    \cm\,\frac{d\vmem}{dt}
    = \isyn - \iion
    \label{eq_hh_membrane}
\end{equation}

where $\cm$ denotes the membrane capacitance, $\isyn$ represents the total synaptic input current, and $\iion$ is the net ionic current, comprising the sodium, potassium, and leak currents, given by:
\begin{equation}
    \label{eq_ion}
    \iion
    = \gna\,m^{3}h\,(\vmem-\ena) + \gk\,n^{4}\,(\vmem-\ek) + \gl\,(\vmem-\el)
\end{equation}

The quantities $\gna$, $\gk$, and $\gl$ are the maximal sodium, potassium, and leak conductances, respectively, $\ena$, $\ek$, and $\el$ are their corresponding reversal potentials, defined relative to the resting potential $\vrest$.The channel-gating variables $m$, representing sodium activation, $h$, representing sodium inactivation, and $n$, representing potassium activation, evolve according to
\begin{equation}
    \frac{dx}{dt}
    = \alpha_x(V)(1-x)-\beta_x(V)x,
    \qquad x\in\{m,h,n\}
    \label{eq_hh_gating}
\end{equation}

Writing the membrane voltage relative to rest as $v \equiv \vmem-\vrest$, the voltage-dependent transition rates are given by
\begin{align}
    \alpha_m(\vmem) &= \frac{2.5-0.1 v}{e^{\,2.5-0.1 v}-1},
    &
    \beta_m(\vmem) &= 4e^{-v/18},
    \label{eq_alpha_beta_m}\\
    \alpha_h(\vmem) &= 0.07e^{-v/20},
    &
    \beta_h(\vmem) &= \frac{1}{1+e^{\,3-0.1 v}},
    \label{eq_alpha_beta_h}\\
    \alpha_n(\vmem) &= \frac{0.1-0.01 v}{e^{\,1-0.1 v}-1},
    &
    \beta_n(\vmem) &= 0.125e^{-v/80}
    \label{eq_alpha_beta_n}
\end{align}
The constants used in the study are summarized in Table~\ref{tab_hhconst}.

\begin{table}[t]
\centering
\caption{Constants of the Hodgkin-Huxley neuron model.}
\label{tab_hhconst}
\begin{tabular}{lll}
    \toprule
    Symbol & Value & Unit \\
    \midrule
    $\cm$ & $1$ & $\mu\mathrm{F/cm^2}$ \\
    $\gna,\,\gk,\,\gl$ & $120,\,36,\,0.3$ & $\mathrm{mS/cm^2}$ \\
    $\ena,\,\ek,\,\el$ & $\vrest+115,\,\vrest-12,\,\vrest+10.6$ & $\mathrm{mV}$ \\
    $\vrest$ & $0$ & $\mathrm{mV}$ \\
    \bottomrule
\end{tabular}
\end{table}

\subsubsection{Synaptic Transmission}
Synaptic transmission is modeled using a kinetic-synapse (KS) formulation~\citep{des98}, in which presynaptic membrane activity regulates postsynaptic receptor activation through a voltage-dependent transmitter-release function. The effective transmitter concentration is described by a baseline-corrected sigmoid:
\begin{equation}
    \trn(\vpre)
    = \tmax \frac{\sigma(\vpre)-\sigma(\vrest)}{1-\sigma(\vrest)},
    \qquad
    \sigma(V)
    =\frac{1}{1+e^{-\frac{V-\vp}{\kp}}}
    \label{eq_tsig}
\end{equation}

where $\vpre$ denotes the presynaptic membrane potential, $\vrest$ is the resting membrane potential, and $\trn(\vpre)$ represents the effective transmitter concentration as a function of presynaptic voltage. The quantity $\tmax$ specifies the maximum transmitter concentration, while $\sigma(V)$ is a dimensionless sigmoid function of membrane potential, whose midpoint is determined by $\vp$, and $\kp$ controls the slope. The baseline correction ensures that $\trn(\vrest)=0$, preventing transmitter release at the resting potential.

The released transmitter subsequently regulates the activation of postsynaptic receptors. Let $r$ denote the fraction of activated postsynaptic receptors. Its dynamics are described by first-order binding kinetics:
\begin{equation}
    \frac{dr}{dt}
    = \alpha\,\trn(\vpre)(1-r)-\beta r
    \label{eq_receptor}
\end{equation}

where $\alpha$ and $\beta$ are the receptor-binding and receptor-unbinding rate constants, respectively. The receptor activation increases with transmitter concentration and decays in its absence. In the conventional KS formulation, the synaptic conductance is proportional to the fraction of activated postsynaptic receptors:
\begin{equation}
    \gsyn
    = \mathbf{G}_{\mathrm{s}}r
\end{equation}

where $\mathbf{G}_{\mathrm{s}}$ denotes the maximum synaptic conductance. The study extends this formulation to connections between adjacent layers by replacing the fixed synaptic strengths with a learnable weight matrix $W$. Accordingly, the postsynaptic conductance for layer $l+1$ is computed as
\begin{equation}
    \gsyn^{l+1}
    = W^l r^l,
    \label{eq_gstd}
\end{equation}

Finally, the synaptic conductance determines the current entering each postsynaptic neuron according to
\begin{equation}
    I_{\mathrm{syn}}^{l+1}
    = \gsyn^{l+1}
    \left(\erev-V^{l+1}\right)
    \label{eq_isyn}
\end{equation}

where $\erev$ is the synaptic reversal potential. This conductance based formulation makes the synaptic current dependent on both the activation of postsynaptic receptors and the difference between the reversal potential and the postsynaptic membrane potential.

The parameter values used in the kinetic-synapse model are summarized in table~\ref{tab_dksconst}.

\begin{table}[t]
\centering
\caption{Constants of the kinetic synapse model.}
\label{tab_dksconst}
\begin{tabular}{lll}
    \toprule
    Symbol & Value & Unit \\
    \midrule
    $\tmax$ & $1$ & $\mathrm{mM}$ \\
    $\alpha$ & $0.072$ & $\mathrm{mM^{-1}ms^{-1}}$ \\
    $\beta$ & $0.02$ & $\mathrm{ms^{-1}}$ \\
    $\erev,\,\vp,\,\kp$ & $\vrest+65,\,\vrest+20,\,5$ & $\mathrm{mV}$ \\
    \bottomrule
\end{tabular}
\end{table}

\subsubsection{Numerical Simulation}
The neuronal and synaptic equations define the dynamics of the proposed network independently of a particular computing substrate. In principle, these dynamics can be implemented on neuromorphic hardware capable of realizing conductance based neuronal models, synaptic receptor kinetics, and weighted inter-neuronal connections. To establish and evaluate the proposed framework, its neuronal and synaptic dynamics are implemented and investigated through discrete-time numerical simulations. This provides a proof of principle demonstration of the integrated architecture and enables a systematic evaluation of its computational behavior.

For a simulation duration $\tsim$ with a step size $dt$, the number of discrete time steps $\nts$ is determined by
\begin{equation}
    \nts
    = \left\lceil \frac{\tsim}{dt} \right\rceil
    \label{eq_nsteps}
\end{equation}

Thus, $\nts$ updates are performed over the simulated interval, and the duration used in each experiment is specified in the corresponding experimental settings.

The HH dynamics are integrated using the exponential Euler method~\citep{rus78}. Assuming that the channel-gating variables and synaptic conductances remain constant over each integration interval, the membrane-potential equation becomes a linear first-order differential equation with an analytical exponential solution. The membrane potential is therefore advanced according to
\begin{equation}
    \vmem_{k+1}
    = V_k^\infty
    + \left(\vmem_k - V_k^\infty\right)
    \exp\left(-\frac{G_k\Delta t}{\cm}\right)
    \label{eq_veuler}
\end{equation}
where the instantaneous equilibrium potential $V^\infty$ at time-step $k$ is given by
\begin{equation}
    V_k^\infty
    =\frac{\gna m_k^3 h_k \ena + \gk n_k^4 \ek + \gl \el +  \gsyn_k \erev}
    {\gna m_k^3 h_k + \gk n_k^4 + \gl + \gsyn_k}
    \label{eq_vinf}
\end{equation}

The exponential Euler method captures the exponential relaxation of the membrane potential exactly under the frozen-conductance assumption. Compared with the explicit forward Euler method, this approach offers improved numerical stability for the membrane-potential dynamics, particularly when the membrane time constant is small relative to the integration step size.

Following the voltage update, the channel-gating variables are advanced using the newly computed membrane potential:
\begin{equation}
    x_{k+1}
    = x^\infty(v_{k+1}) + \left(x_k-x^\infty(v_{k+1})\right) e^{-dt\left(\alpha_x(v_{k+1})+\beta_x(v_{k+1})\right)},
    \qquad x\in\{m,h,n\}
    \label{eq_xeuler}
\end{equation}

where $v_k=V_k-\vrest$ is the membrane potential relative to its resting value. The steady-state value of each gating variable is
\begin{equation}
    x^\infty(v)
    = \frac{\alpha_x(v)}
    {\alpha_x(v)+\beta_x(v)}
    \label{eq_xinf}
\end{equation}

The voltage-dependent rate functions $\alpha_n$ and $\alpha_m$ have removable singularities at $v=10\,\mathrm{mV}$ and $v=25\,\mathrm{mV}$, respectively. These rates can be expressed in terms of the auxiliary function
\begin{equation}
    \psi(z)=\frac{z}{e^z-1}
\end{equation}
as
\begin{equation}
    \alpha_n(v)
    =0.1\,\psi\left(\frac{10-v}{10}\right),
    \qquad
    \alpha_m(v)
    =\psi\left(\frac{25-v}{10}\right)
    \label{eq_rate_functions}
\end{equation}

The singularity of $\psi$ at $z=0$ is removable, with $\lim_{z\to 0}\psi(z)=1$. To avoid numerical instability near this point, the implementation evaluates $\psi$ using the following series approximation whenever $|z|<0.1$:
\begin{equation}
    \psi(z) \approx
    1-\frac{z}{2} + \frac{z^2}{12} - \frac{z^4}{720}
    \label{eq:vtrap}
\end{equation}

The approximation recovers the limiting values $\alpha_m=1$ and $\alpha_n=0.1$ at their respective singular points.

The synaptic conductances are computed from the receptor gating traces of the presynaptic neurons. For a connection from layer $l$ to layer $l+1$, the weighted synaptic input at time step $k$ is given by
\begin{equation}
    u^{l+1}_k
    = W^l r^l_k
    \label{eq_gsyn_weighted}
\end{equation}

Since the synaptic weights can take both positive and negative values, the weighted input is not necessarily non-negative. Therefore, an element-wise softplus transformation is applied to obtain the postsynaptic conductances:
\begin{equation}
    \gsyn^{l+1}_k
    = \zeta\left(u^{l+1}_k\right),
    \qquad
    \zeta(u)=\frac{1}{b}\ln\left(1+e^{bu}\right)
    \label{eq_gsyn}
\end{equation}

where $\zeta$ denotes the softplus function and $b>0$ controls its sharpness. This transformation ensures positive conductances while allowing the network to learn unconstrained synaptic weights.

The receptor-gating dynamics are integrated separately using the exponential Euler method. Assuming that the presynaptic membrane potential, and hence the effective transmitter concentration, remains constant over each time step at its value evaluated at the beginning of the interval, the receptor gating variable is updated according to
\begin{equation}
    r_{k+1}
    = r^\infty_k + (r_k-r^\infty_k) e^{-dt(\alpha \trn(V_{\mathrm{pre},k})+\beta)}
    \label{eq_reuler}
\end{equation}
where
\begin{equation}
    r^\infty_k
    = \frac{\alpha \trn(V_{\mathrm{pre},k})}{\alpha\trn(V_{\mathrm{pre},k})+\beta}
    \label{eq_rinf}
\end{equation}

The update analytically integrates the receptor-gating dynamics under the constant-transmitter assumption over each time step. The updated receptor-gating traces are then used to calculate the synaptic conductances for the subsequent time step through equations~\eqref{eq_gsyn_weighted} and~\eqref{eq_gsyn}. All simulations are initialized using
\begin{equation}
    V_1=\vrest,
    \qquad
    x_1=x^\infty(0),\quad x\in\{m,h,n\},
    \qquad
    r_1=0
    \label{eq_hidinit}
\end{equation}

Thus, the membrane potential and ion-channel gating variables initially correspond to their intrinsic resting equilibrium values, while the receptor population begins in the deactivated state.

The HH and KS dynamics are coupled through the synaptic conductance. At each simulation step, the conductances generated from the currently available receptor-gating traces provide the synaptic input to the HH dynamics. The resulting presynaptic membrane potentials drive the subsequent receptor-gating updates, which in turn determine the synaptic conductances supplied at the next time step. This staggered integration scheme enables the coupled evolution of neuronal and synaptic dynamics.

\subsubsection{Hidden Layer Inference}
For compactness, $\hh(\gsyn)$ denotes the membrane-potential trajectory obtained by integrating the HH dynamics according to equations~\eqref{eq_veuler}--\eqref{eq_xinf} for a given synaptic conductance trace $\gsyn$. Similarly, $\ks(\vpre)$ denotes the receptor-gating activity obtained by integrating the KS dynamics according to equations~\eqref{eq_reuler}--\eqref{eq_rinf} in response to a presynaptic membrane potential $\vpre$.

Within each column $c$, the synaptic conductance received from the preceding layer drives the membrane potential dynamics of the current layer. The resulting voltage trajectory is then converted into receptor-gating activity through the KS dynamics, which is subsequently transformed into synaptic conductance to drive the next layer. This sequence of transformations is expressed as
\begin{align}
    \vmem^l_c
    &= \hh\left(\gsyn^l_c\right)
    \label{eq:hidden_voltage}\\
    r^l_c
    &= \ks\left(\vmem^l_c\right)
    \label{eq:hidden_receptor}\\
    \gsyn^{l+1}_c
    &= \zeta\left(W^l_c r^l_c\right)
    \label{eq:hidden_conductance}
\end{align}
The softplus transformation $\zeta$ is applied element-wise, as defined in equations~\eqref{eq_gsyn_weighted}--\eqref{eq_gsyn}. The complete temporal trajectories of the membrane potentials and receptor-gating variables are retained throughout inference, allowing the conductances transmitted between successive layers to evolve over time. The resulting layer-wise inference procedure is summarized in Algorithm~\ref{alg_hidinf}.

\begin{algorithm}[t]
\caption{Layer-wise inference through a hidden layer $l$}
\label{alg_hidinf}
\begin{algorithmic}[1]
\REQUIRE Conductance $G^{l}$
\ENSURE Voltage $V^{l}$, gating trace $r^{l}$, Conductance $G^{l+1}$

\STATE Initialize $V^{l}_1, m^{l}_1, h^{l}_1, n^{l}_1$ using equation~\eqref{eq_hidinit}
\FOR{$t=1$ \TO $\nts-1$}
    \STATE Compute $V^{l}_{t+1}$ from $G^{l}_t$ using equations~\eqref{eq_isyn} and \eqref{eq_veuler}
    \STATE Update $m^{l}_{t+1}$, $h^{l}_{t+1}$, $n^{l}_{t+1}$ using equation~\eqref{eq_xeuler}
\ENDFOR

\STATE Initialize $r^{l}_1$ using equation~\eqref{eq_hidinit}
\FOR{$t=1$ \TO $\nts-1$}
    \STATE Compute $r^{l}_{t+1}$ from $V^{l}_t$ using equation~\eqref{eq_reuler}
\ENDFOR

\STATE Compute $G^{l+1}$ using equation~\eqref{eq_gsyn}
\RETURN $G^{l+1}$
\end{algorithmic}
\end{algorithm}

\subsubsection{Output Layer Inference}
For a single-column network ($\nc=1$), the output population follows the same inference procedure as a hidden population, without lateral interactions. For networks with multiple columns ($\nc>1$), the output populations are simulated synchronously to incorporate lateral interactions between adjacent columns. The columns are arranged in a ring, such that each output population receives lateral input from its preceding column.

For each column $c$ at each discrete time step $k$, the receptor-gating variables of all output populations are first updated according to the KS dynamics in equation~\eqref{eq_reuler}, using their respective membrane potentials from the preceding time step:
\begin{equation}
    r_{c,k}
    = \ks(V_{c,k-1})
    \label{eq_orec}
\end{equation}

The updated receptor-gating activity of each column is then used to generate a lateral conductance for its successor in the ring:
\begin{equation}
    \gsyn^{\mathrm{lat}}_{c,k}
    = \zeta(W^{\mathrm{lat}}_{p(c)}r_{p(c),k})
    \label{eq_glat}
\end{equation}

where $W^{\mathrm{lat}}_{p(c)}$ is the learnable lateral weight matrix associated with the connection from column $p(c)$ to column $c$. The lateral conductance is combined with the feedforward conductance received from the preceding layer to form the synaptic conductance driving each output population:
\begin{equation}
    \gsyn^{\mathrm{sum}}_{c,k}
    = \gsyn^{\mathrm{ff}}_{c,k}+\gsyn^{\mathrm{lat}}_{c,k}
    \label{eq_gsum}
\end{equation}

where $\gsyn^{\mathrm{ff}}_{c,k}$ denotes the feedforward conductance generated through the layer-wise inference procedure. Finally, the membrane potential and channel-gating variables of each output population are advanced using the combined synaptic conductance. The state transition is expressed as
\begin{equation}
    \left(V,m,h,n\right)_{c,k}
    = \hh_{s}\left(\left(V,m,h,n\right)_{c,k-1}, \gsyn^{\mathrm{sum}}_{c,k}
    \right)
    \label{eq_ohh}
\end{equation}
where $\hh_{s}$ denotes a single integration step of the HH dynamics. The synchronous update allows the output populations to integrate both feedforward input and lateral influences while preserving the temporal dynamics of their neuronal and synaptic states. The complete multi-column output inference procedure is summarized in Algorithm~\ref{alg_outinf}.

\begin{algorithm}[t]
\caption{Synchronous inference across output columns}
\label{alg_outinf}
\begin{algorithmic}[1]
\REQUIRE Feedforward conductances $\{\gsyn^{\mathrm{ff}}_c\}_{c=1}^{\nc}$
\ENSURE Output voltages $\{V_c\}_{c=1}^{\nc}$
\STATE Initialize $\{V_{c,1}, m_{c,1}, h_{c,1}, n_{c,1}, r_{c,1}\}_{c=1}^{\nc}$ using equation~\eqref{eq_hidinit}

\FOR{$t=2$ \TO $\nts$}
    \FOR{$c=1$ \TO $\nc$}
        \STATE Update $r_{c,t}$ using equation~\eqref{eq_orec}
    \ENDFOR
    
    \FOR{$c=1$ \TO $\nc$}
        \STATE Compute $\gsyn^{\mathrm{lat}}_{c,k}$ using equation~\eqref{eq_glat}
        \STATE Compute $\gsyn^{\mathrm{sum}}_{c,k}$ using equation~\eqref{eq_gsum}
        \STATE Update $(V,m,h,n)_{c,t}$ using equation~\eqref{eq_ohh}
    \ENDFOR
\ENDFOR
\RETURN $\{V_c\}_{c=1}^{\nc}$
\end{algorithmic}
\end{algorithm}

\subsubsection{Computational Considerations}
The proposed architecture is designed with neuromorphic computing as its intended hardware substrate, drawing on the computational principles of biological neural systems. Unlike simplified integrate-and-fire models, the HH model explicitly captures the ionic conductances and voltage-dependent channel dynamics underlying neuronal excitability. Although this biological detail introduces substantial computational overhead on conventional digital hardware~\citep{izh04}, it offers a closer correspondence to conductance based neuromorphic circuits.

Several hardware approaches have demonstrated the potential to reproduce such dynamics. Subthreshold transistors exhibit exponential current-voltage relationships that can be exploited to approximate voltage-gated ion-channel dynamics, enabling compact circuit implementations of conductance-based neurons~\citep{ind15}. Memristive devices have likewise been investigated as physical substrates for reproducing HH-like neuronal dynamics~\citep{pic13}. More broadly, analog computation offers opportunities for improved energy efficiency in applications that can tolerate limited numerical precision~\citep{sar98}.

In the present study, conventional digital simulations provide the means to establish the model, evaluate its dynamics, and investigate its computational behavior. The underlying architecture is nevertheless intended to provide a foundation for future neuromorphic implementations.

\subsection{Learning Mechanism}
\subsubsection{Predictive Coding Principle}
The learning procedure follows the predictive-coding (PC) framework~\citep{van26}, in which each neuronal population predicts the activity of the subsequent population, and synaptic weights are adjusted to minimize the resulting local prediction errors. In this model, neuronal activity is represented by the receptor-gating variable, and the activity used by the learning rule is obtained by averaging the variable over the simulation period. The prediction generated by layer $l-1$ is defined as
\begin{equation}
    \mu^{l}
    = \mathcal{A}\left(\zeta\left(W^{l-1} r^{l-1}\right)\right)
    \label{eq_mu}
\end{equation}

The operator $\mathcal{A}$ represents the postsynaptic response and temporal averaging:
\begin{equation}
    \mathcal{A}(g)
    = \frac{1}{\nts}\sum_{k=1}^{\nts}\left[\ks\left(\hh(g)\right)\right]_k
    \label{eq_pavg}
\end{equation}

Thus, each prediction is obtained by transforming the presynaptic activity into a synaptic conductance, simulating the postsynaptic HH dynamics, followed by averaging the resulting receptor-gating response over time. Given a target activity $a$ and its prediction $\mu$, the local prediction error is
\begin{equation}
    \epsilon^l = a^l-\mu^l
    \label{eq_perr}
\end{equation}

The energy associated with the layer $l$ is defined as the squared prediction error:
\begin{equation}
    \eng^{l}
    = \frac{1}{2} \left(\epsilon^l\right)^2
    \label{eq_leng}
\end{equation}

Consequently, the total energy of the network is defined as:
\begin{equation}
    \eng
    =\sum_{c=1}^{\nc}\sum_{l=1}^{\nl-1}\eng^{l}_c
    + \ind(\nc>1)\sum_{c=1}^{\nc}\eng^\nl_c,
    \label{eq_neteng}
\end{equation}

where $L$ denote the number of layers and $\mathbb{I}(\nc>1)$ is an indicator function that equals one when multiple columns are present and zero otherwise. Together, these terms quantify prediction errors across the network. For multiple columns, the lateral energy captures the discrepancy between the target activity and the prediction generated by combining feedforward and lateral inputs. Each energy is minimized locally, without requiring gradients to propagate across the entire network.

\subsubsection{Gradient Computation}
Let the postsynaptic state at time step \(k\) be
\begin{equation}
    s_{k}
    = (V_{k},n_{k},m_{k},h_{k},r_{k})
    \label{eq_sv}
\end{equation}

Its evolution is represented by
\begin{equation}
    s_{k+1}
    = \Phi_{hk}(s_{k},G_{k})
    \label{eq_stran}
\end{equation}

where \(\Phi_{hk}\) represents the numerical updates of the HH and receptor-gating dynamics. Since the local energy depends directly only on the receptor-gating variables, we first obtain its gradient with respect to receptor activity. Using the squared prediction error, this gradient is
\begin{equation}
    \delta_{\mathbf{r},k}
    \equiv \frac{\partial \eng}{\partial r_{k}}
    = -\frac{1}{\nts}\boldsymbol{\epsilon}
    \label{eq_rgrad}
\end{equation}

Since the energy has no direct dependence on the membrane potential or the HH gating variables, their corresponding gradients are zero. Consequently, the gradient contribution with respect to the complete neuronal state is
\begin{equation}
    \delta_{\mathbf{s},k}
    \equiv \frac{\partial \eng}{\partial s_{k}}
    =
    \begin{bmatrix}
        \mathbf{0}, \, \mathbf{0}, \, \mathbf{0}, \, \mathbf{0}, \, \delta_{\mathbf{r},k}
    \end{bmatrix}^\top
    \label{eq_sgrad}
\end{equation}

Let us define the state and conductance Jacobians as:
\begin{equation}
    \mathbf{J}_{\mathbf{s},k}
    = \frac{\partial s_{k+1}}{\partial s_{k}},
    \qquad
    \mathbf{J}_{\mathbf{G},k}
    = \frac{\partial s_{k+1}}{\partial\mathbf{G}_{k}}
\end{equation}

Subsequently, the adjoint variables satisfy the backward recursion
\begin{equation}
    \Lambda_{k}
    = \frac{\partial\eng} {\partial s_{k}}
    = \delta_{\mathbf{s},k}+\mathbf{J}_{s,k}^\top
    \Lambda_{k+1}
    \label{eq_adgrad}
\end{equation}

With $\Lambda_{\nts}=\mathbf{0}$, the gradient with respect to the input conductance is consequently
\begin{equation}
    \delta_{\mathbf{G},k}
    = \frac{\partial\eng}{\partial\mathbf{G}_{k}}
    = \mathbf{J}_{\mathbf{G},k}^\top \Lambda_{k+1}
    \label{eq_ggrad}
\end{equation}

Applying the chain rule, the gradient with respect to presynaptic activity $a$ is
\begin{equation}
    \frac{\partial \eng}{\partial a}
    = W^{\mathsf T} \sum_{k=1}^{\nts} \left(\delta_{\mathbf{G},k} \odot \zeta'(u_{k})\right)
    \label{eq_grada}
\end{equation}

where, the derivative of the softplus function is
\begin{equation}
    \zeta'(u)
    =\frac{1}{1+e^{-b\,u}}
\end{equation}

Subsequently, the gradient with respect to the synaptic weight matrix is
\begin{equation}
    \frac{\partial \eng}{\partial W}
    = \sum_{k=1}^{\nts}\left(\delta_{\mathbf{G},k} \odot \zeta'(u_{k})\right) a_{k}^\top
    \label{eq_gradw}
\end{equation}

\subsubsection{Activity Inference and Synaptic Adaptation}
The activity of a layer is the temporal average of its receptor-gating trace,
\begin{equation}
    a^{l}_{c}
    = \frac{1}{\nts}\sum_{k=1}^{\nts} r^{l}_{c,k}
    \label{eq_aup}
\end{equation}

which in hardware corresponds to integrating the gating signal over the presentation window of a stimulus. The input layer is driven by the stimulus, the output layer is clamped to a target activity $\tilde{y}$ set by the label, and the hidden layer is free. The hidden layer first settles to the activity $a^{l}_{c}$ produced by its feedforward drive. This activity is then corrected by gradient steps as follows:
\begin{equation}
    a^{l}_{c}
    \leftarrow a^{l}_{c} - \gamma\,\frac{\partial \eng^{l}_{c}}{\partial a^{l}_{c}},
    \qquad l = 2,3,\hdots,\nl-1
    \label{eq_upda}
\end{equation}

Here $\gamma$ is the activity inference step size. The inferred activity $a^{l}_{c}$ moves the hidden layer in the direction that reduces the output error. Each feedforward connection is then adapted by gradient descent on its own local energy:
\begin{equation}
    W^{l}_{c}
    \leftarrow W^{l}_{c}-\eta\,\frac{\partial \eng^{l}_{c}}{\partial W^{l}_{c}},
    \qquad l = 1,2,\hdots,\nl-1
    \label{eq_updw}
\end{equation}

where $\eta$ is the synaptic learning rate. The inferred activity is treated as a constant, so no gradient is propagated through equation~\eqref{eq_upda}. The gradient of each connection depends only on the presynaptic gating trace and on the error and adjoint state of the postsynaptic population, so the connections are updated independently of one another.

\subsubsection{Lateral Learning Across Columns}
For $\nc>1$, the output populations are coupled through the ring of equation~\eqref{eq_tbtlat}, and the lateral weights $W^{\mathrm{lat}}_{\mathcal{P}(c)}$ are learned from a local energy in the same way as the feedforward weights. For $\nc=1$ there is no lateral pathway, and the lateral term of equation~\eqref{eq_neteng} vanishes.

Let $r^{\nl}_{c}$ be the output gating activity produced by the coupled output dynamics of equations~\eqref{eq_orec}--\eqref{eq_ohh}. The predecessor's trace $r^{\nl}_{\mathcal{P}(c)}$ and the feedforward conductance $\gsyn^{\mathrm{ff}}_{c}$ are treated as given inputs. The lateral and total conductances then follow from equations~\eqref{eq_glat} and~\eqref{eq_gsum}, and the lateral prediction of column $c$ is
\begin{equation}
    \mu^{\mathrm{lat}}_{c}
    = \mathcal{A}\left(\gsyn^{\mathrm{sum}}_{c}\right)
    \label{eq:lateral_prediction}
\end{equation}
which differs from equation~\eqref{eq_mu} only in that the postsynaptic response is driven by the combined feedforward and lateral conductance. Its error with respect to the target defines the lateral energy:
\begin{equation}
    \eng^{\mathrm{lat}}_{c}
    = \frac{1}{2}\left(\epsilon^{\mathrm{lat}}_{c}\right)^2,
    \qquad
    \epsilon^{\mathrm{lat}}_{c} = \tilde{\mathbf{y}}-\mu^{\mathrm{lat}}_{c}
    \label{eq:lateral_energy}
\end{equation}

The lateral conductance has the same softplus form as the feedforward conductance and adds to the total conductance of equation~\eqref{eq_gsum}, so its gradient follows the same steps. The adjoint recursion of equations~\eqref{eq_adgrad}--\eqref{eq_ggrad} is run through the output population of column $c$ with $\epsilon=\epsilon^{\mathrm{lat}}_{c}$ in equation~\eqref{eq_rgrad}. equation~\eqref{eq_gradw} then gives $\partial\eng^{\mathrm{lat}}_{c}/\partial W^{\mathrm{lat}}_{\mathcal{P}(c)}$ with presynaptic trace $a_k=r^{\nl}_{\mathcal{P}(c),k}$ and $u_k=W^{\mathrm{lat}}_{\mathcal{P}(c)}\,r^{\nl}_{\mathcal{P}(c),k}$. The update of equation~\eqref{eq_updw} is followed:
\begin{equation}
    W^{\mathrm{lat}}_{\mathcal{P}(c)}
    \leftarrow W^{\mathrm{lat}}_{\mathcal{P}(c)} - \eta\,\frac{\partial \eng^{\mathrm{lat}}_{c}}{\partial W^{\mathrm{lat}}_{\mathcal{P}(c)}}
    \label{eq_updwl}
\end{equation}

The projection keeps the lateral coupling excitatory since higher predecessor activity can then only increase the lateral conductance. As $r^{\nl}_{\mathcal{P}(c)}$ and $\gsyn^{\mathrm{ff}}_{c}$ are held fixed, no gradient flows through the coupled output dynamics, and each lateral connection is trained only from its own energy.

\subsubsection{Numerical Simulation}
\label{sec_learnsim}
The learning rules above are simulated on classical hardware based on the discrete-time scheme of section~\ref{sec_infer}. The backward recursion of equations~\eqref{eq_adgrad}--\eqref{eq_ggrad} is the reverse pass through this unrolled simulation. The same pass yields the gradients of equations~\eqref{eq_grada} and~\eqref{eq_gradw}.

The input gating traces $r^{1}$ do not depend on the weights, so they are computed once from the encoded input voltages. The one-hot labels $\mathbf{y}_b$ are mapped to target activities
\begin{equation}
    \tilde{\mathbf{y}}_b = r^\infty\,\mathbf{y}_b
    \label{eq_ycla}
\end{equation}

This keeps the targets within the range of activities that the output population can realize. The gradient is passed to the Adam optimizer~\citep{kin15} with a learning rate $\eta$, and the resulting step replaces $\eta\,\frac{\partial\eng}{\partial W}$ in equations~\eqref{eq_updw} and~\eqref{eq_updwl}. Each weight matrix has its own optimizer state.

\subsubsection{Incremental Approach}
The complete procedure is summarized in Algorithm~\ref{alg_learn}. The feedforward connections of all columns are updated first and independently of one another. The lateral weights are updated afterwards because they require the coupled simulation of all output populations. When multiple columns are present, the lateral weights are updated after the feedforward updates. Importantly, the feedforward conductance used in the lateral stage is the value computed before the current update to $W_c$.

In conventional predictive-coding learning, activity inference is iterated towards equilibrium before the synaptic weights are updated. Incremental predictive coding (IPC), by contrast, interleaves multiple inference and weight update steps~\citep{sal24}. The procedure used here performs one inference step and then updates the local weights.

\begin{algorithm}[t]
\caption{Learning procedure of predictive coding}
\label{alg_learn}
\begin{algorithmic}[1]
\REQUIRE Input voltages $\vmem^{1}$, one-hot labels $y$, learning rates $\eta$, $\gamma$
\STATE Compute the input gating traces $r^{1}=\ks(\vmem^{1})$
\STATE Map labels $y$ to target activities $\tilde{\mathbf{y}}$ using equation~\eqref{eq_ycla}
\STATE Initialize $W_c$

\FOR{each epoch}
    \FOR{$c=1$ \TO $\nc$}
        \FOR{$l=\nl-1$ \TO $2$}
            \STATE Compute $r^{l}_c$, $a^{l}_c$ and $\gsyn^{l}_c$ using equations~\eqref{eq:hidden_voltage}--\eqref{eq:hidden_conductance} and~\eqref{eq_aup}
            \STATE Compute $\frac{\partial\eng^{l}_c}{\partial a^{l}_c}$ and $\frac{\partial\eng^{2}_c}{\partial W^{2}_c}$ using equations~\eqref{eq_grada} and~\eqref{eq_gradw}
            \STATE Update $\hat{a}^{l}_c$ using equation~\eqref{eq_upda}
            \STATE Update $W^{l}_c$ using equations~\eqref{eq_updw}
        \ENDFOR
        \STATE Compute $\frac{\partial\eng^{1}_c}{\partial W^{1}_c}$ using equation~\eqref{eq_gradw}
        \STATE Update $W^{1}_c$ using equations~\eqref{eq_upda}
    \ENDFOR
    \IF{$\nc>1$}
        \STATE Compute $\vmem^{\nl}_c$ using Algorithm~\ref{alg_outinf} , and $r^{\nl}_c=\ks(\vmem^{\nl}_c)$
        \FOR{$c=1$ \TO $\nc$}
            \STATE Compute $\gsyn^{\mathrm{lat}}_c$ and $\gsyn^{\mathrm{sum}}_c$ using equations~\eqref{eq_glat} and~\eqref{eq_gsum}
            \STATE Compute $\frac{\partial\eng^{\mathrm{lat}}_c}{\partial W^{\mathrm{lat}}_{\mathcal{P}(c)}}$ using equation~\eqref{eq_gradw}
            \STATE Update $W^{\mathrm{lat}}_{\mathcal{P}(c)}$ using equation~\eqref{eq_updwl}
        \ENDFOR
    \ENDIF
\ENDFOR
\end{algorithmic}
\end{algorithm}

\subsubsection{Biological Plausibility}
Each weight matrix is updated using its associated prediction energy, without propagating an error gradient through the complete layer hierarchy or across coupled columns. This locality is nevertheless limited. Within each layer, gradients are calculated by backpropagation through time, which introduces non-local dependencies across simulation steps. The method is therefore best characterized as layer-local learning rather than as a fully biologically plausible learning rule.

\subsubsection{Convergence Analysis}
In standard predictive-coding formulations, inference and synaptic updates alternate to minimize a shared energy function~\citep{fri05}. Under suitable conditions, such as a lower-bounded energy and updates that decrease it monotonically, the resulting sequence of energy values converges~\citep{bot18}. Convergence results have also been established for IPC under specific assumptions~\citep{sal24}. More generally, however, convergence depends on the network parameters, update rules, and initial conditions. Formal analyses typically impose restrictions such as sufficiently small weights and appropriate initializations~\citep{fri22}. Similar considerations apply to backpropagation-based learning, for which convergence is likewise not guaranteed under arbitrary optimization settings.

\subsection{Architectural Rationale}
The proposed architecture brings together four complementary elements each of which serves a distinct role. These choices are not unique, and each entails a trade-off between biological detail, computational cost, and architectural complexity.

Unlike integrate-and-fire models, in which action potentials are generated by an imposed threshold-and-reset mechanism, the HH model produces action potentials, refractoriness, and transitions from transient to sustained firing through voltage-gated conductances~\citep{izh06}. Synaptic input is also represented as a conductance, making its effect dependent on the instantaneous membrane state. These features are central to the present study, which investigates learning in a network whose computation emerges from neuronal dynamics rather than from a prescribed activation function. The choice is further motivated by differentiability. As the simulated HH equations evolve continuously, the model does not require a surrogate gradient to approximate a spike threshold. In addition, HH-like dynamics have been implemented in analog and memristive circuits~\citep{ind15,pic13}, suggesting a possible route towards hardware in which neuronal dynamics are realized physically rather than computed through numerical integration.

The HH model produces continuous membrane-voltage trajectories, and the KS model~\citep{des98} transforms these trajectories directly into transmitter concentration, receptor activation, and synaptic conductance without first identifying discrete spike events. This avoids reintroducing a threshold-based representation into the communication pathway. The KS model also provides additional properties that are useful to the architecture. The receptor variable is bounded between zero and one, so its temporal average provides a well-defined measure of neuronal activity that can be used both as the quantity predicted during learning and as the network readout. Moreover, the relatively slow decay of receptor activation integrates successive presynaptic events into a smoother signal. As the transformation is differentiable almost everywhere, gradients can also be propagated from activity errors to the synaptic weights

End-to-end backpropagation differentiates through the simulations of all network layers and, in a multi-column network, through interactions among the output columns. Predictive coding~\citep{fri05} instead assigns each connection a local prediction objective. A presynaptic population predicts the activity of its target population, and the associated weights are adjusted to reduce the resulting prediction error. Such locality is potentially useful for hardware in which long-range error communication is costly and is relevant to prior work on spiking predictive-coding networks, which have largely employed simpler neuronal models~\citep{lee24,oro23,ant25}.

The TBT proposes that multiple cortical columns learn models of the world and contribute to a shared interpretation through inter-column voting~\citep{haw21}. This perspective motivates three features of the proposed architecture. Multiple columns receive the same stimulus while learning independently initialized weights, lateral connections allow each column to influence another, and the final prediction is obtained by averaging activity across columns. This organization provides a modular way to increase model capacity and allows the independent feedforward pathways to be trained in parallel. Taken together, these components form a coherent computational framework. HH neurons provide the underlying state dynamics, KS transforms those dynamics into continuous and bounded synaptic activity, PC supplies local prediction objectives for learning, and the TBT-inspired organization extends processing across interacting columns.

\subsection{Intersecting Perspectives}
Predictive coding provides a hierarchical account of cortical processing in which higher-level populations generate predictions and lower-level populations encode prediction errors~\citep{rao99}. This principle has been extended to spiking neural networks, although many existing implementations use simplified neuronal models. For example, \citet{lee24} proposed a spiking predictive-coding network based on adaptive exponential integrate-and-fire neurons, with feedforward gist signaling and distinct populations for positive and negative prediction errors. \citet{oro23} demonstrated predictive coding with leaky integrate-and-fire neurons and local synaptic updates, and discussed the possibility of incorporating more detailed neuronal models, including HH neurons. A broader review classifies spiking predictive-coding approaches according to how prediction errors are represented and communicated~\citep{ant25}. The combination of conductance-based neuronal dynamics and predictive-coding learning therefore remains a relatively underexplored direction. Several studies have explored the integration of PC principles into spiking neural networks, investigating different mechanisms for representing and communicating prediction errors across neuronal populations~\citep{ant25}.

The TBT provides a complementary perspective on cortical inference. It proposes that cortical columns learn object models in location-dependent reference frames through sensorimotor interaction, and reconcile their hypotheses through inter-column voting~\citep{haw21}. The hierarchical temporal memory neuron has been proposed as a possible cellular substrate for this framework; its active dendrites detect sparse patterns of synaptic activity~\citep{haw16}. The Thousand Brains Project implementation, Monty, realises aspects of the theory through interacting learning modules that communicate using a shared messaging protocol and combine sensory features with location and pose information~\citep{lea26}. Unlike the present model, Monty operates at an abstract computational level and does not explicitly simulate biophysical neuronal dynamics.

The architecture investigated in this work is an exploratory synthesis of conductance-based neuronal dynamics, predictive-coding-inspired learning, and TBT-inspired inter-column interaction. It combines HH neurons, continuous kinetic synapses, layer-local prediction energies, and lateral communication between output populations. It does not, however, implement dendritic compartments, location-dependent reference frames, or sensorimotor interaction. Accordingly, it should be viewed as a computational architecture inspired by selected principles of these frameworks, rather than as a comprehensive or established model of cortical computation.

\section{Empirical Study}
\label{empirical}
\providecommand{\gs}{\mathbf{G}_\mathrm{s}}
\providecommand{\cls}{\mathbf{N}_\mathrm{c}}
\providecommand{\ftr}{\mathbf{N}_\mathrm{f}}

\subsection{Evaluation Rationale}
The purpose of this study is to establish a proof of principle for the proposed architecture rather than to claim state-of-the-art performance on a classification benchmark. The evaluation is therefore organized from the single-neuron level to the complete network through three complementary experiments. We characterize the response of an individual Hodgkin-Huxley (HH) neuron to externally applied current, examine signal transmission between a pair of neurons through the kinetic synapse (KS) model, and evaluate whether the layer-local predictive coding rule reduces output prediction energy. We do not compare the resulting classification accuracy directly with that of conventional deep networks. Such a comparison would conflate the effects of the proposed learning mechanism with differences in model size, optimization, and implementation assumptions~\citep{hoo21}.

\subsection{Evaluation Framework}
\subsubsection{Simulation Settings}
All experiments use the neuronal and synaptic models of the theoretical section, with the parameter values of tables~\ref{tab_hhconst} and~\ref{tab_dksconst}. The HH dynamics are integrated with the exponential Euler method of equations~\eqref{eq_veuler}--\eqref{eq_xeuler}. In the learning experiment, gradients are obtained by automatic differentiation through the unrolled simulation of each layer, which carries out the backward recursion of equations~\eqref{eq_adgrad}--\eqref{eq_ggrad}. The simulation settings are summarized in Table~\ref{tab:setup}.

\begin{table}[t]
    \centering
    \caption{Simulation parameters used in the three experiments.}
    \label{tab:setup}
    \small
    \begin{tabular}{lccc}
        \toprule
        Setting & Single neuron & Neuron pair & Learning \\
        \midrule
        Simulation duration (ms) & 200 & 200 & 50 \\
        Number of time steps & 4000 & 4000 & 1000 \\
        Input type & Current pulse & Current pulse & Voltage trace \\
        \bottomrule
    \end{tabular}
\end{table}

\subsubsection{Implementation Adjustments}
\label{sec_adjust}
The adjustments that depart from the theory were introduced to accelerate learning.The transmitter concentration is clipped to $[0,\tmax]$, which suppresses the small negative values that equation~\eqref{eq_tsig} would otherwise take when $V<\vrest$. In addition, the softplus sharpness is $b=30$, for which the softplus has a floor $\zeta(0)=\frac{\ln 2}{b} \approx 0.023$. Moreover, instead of the targets $r^\infty\mathbf{y}$ of equation~\eqref{eq_ycla}, the one-hot label is mapped to
\begin{equation}
    \tilde{\mathbf{y}}
    = 0.1+0.4\,\mathbf{y}
    \label{eq:clamped_activities}
\end{equation}

so that the target neuron receives an activity of $0.5$, and every non-target neuron receives an activity of $0.1$. Both values lie well below the saturation level $r^\infty$. The non-zero value for non-target neurons also reflects the conductance floor, which does not allow an output neuron to be driven to zero activity. To compensate for the imbalance between one target and nine non-target neurons, the output-directed prediction energies use the class-dependent weights
\begin{equation}
    w_{i}
    =
    \begin{cases}
        9, & \tilde{y}_{i}>0.3,\\
        1, & \text{otherwise},
    \end{cases}
    \qquad
    \eng_{c}
    = \frac{1}{2}\sum_{i=1}^{\cls} w_{i}\left(\epsilon_{c,i}\right)^2
    \label{eq_clsw}
\end{equation}

where $\cls$ is the number of classes or output neurons. This weighting counteracts the tendency of the output population to settle at the non-target level, i.e., to remain silent. Other layers of the network use $w_{i}=1$. Further, the activity step is clipped to the operating range of the hidden activity:
\begin{equation}
    \hat{a}
    = \left(
        a
        - \gamma\,\frac{\frac{\partial\eng}{\partial a}}{\left\|\frac{\partial\eng_{c}}{\partial a}\right\|_2+10^{-8}}\right)_{0,\; a_{\max}},
    \qquad
    \quad a_{\max}=0.6
    \label{eq_aupdt}
\end{equation}

The weight gradients are clipped by their Frobenius norm,
\begin{equation}
    \hat{g}_W
    = \frac{\partial\eng}{\partial W}\,\min\!\left(1,\frac{g_{\max}}{\left\|\frac{\partial\eng}{\partial W}\right\|_F}\right),
    \qquad g_{\max}=1
    \label{eq:clipping}
\end{equation}

The clipped gradient is passed to the Adam optimizer~\citep{kin15}. Before training, the feedforward weights of every column are calibrated sequentially, layer by layer, on the first mini-batch so that the initial synaptic drive falls within a prescribed operating range. Let $a^{l}_{b}$ denote the time-averaged presynaptic gating trace of sample $b$, as defined in equation~\eqref{eq_aup}, and let $\langle\cdot\rangle_B$ denote averaging over the mini-batch. The weights are drawn independently for each column as
\begin{equation}
    W^{l}_{c,ij}\sim\mathcal{N}\!\left(\mu^{l}_W,(\sigma^{l}_W)^{2}\right),
    \quad
    \mu^{l}_W=\frac{\mathbf{M}_\mathrm{g}}{\gs\big\langle\sum_j a^{l}_{b,j}\big\rangle_B},
    \quad
    \sigma^{l}_W=\frac{\mathbf{S}_\mathrm{g}}{\gs\big\langle\|a^{l}_{b}\|_2\big\rangle_B}
    \label{eq_cali}
\end{equation}

with $\mathbf{M}_\mathrm{g}=0.2$ and $\mathbf{S}_\mathrm{g}=0.1$. Lateral weights are initialized to zero so that inter-column interactions develop only through learning.

\subsubsection{Stimulation Protocols}
For the single-neuron experiment, a rectangular current pulse is injected directly into the membrane, bypassing the synaptic transformation. The pulse has an amplitude $I_{\mathrm{ext}}\in\{4,6,10\}\,\mu\mathrm{A/cm^2}$ and is applied from $10\,\mathrm{ms}$ to $150\,\mathrm{ms}$.

For the neuron-pair experiment, the presynaptic neuron receives a current pulse of $10\,\mu\mathrm{A/cm^2}$ over the same interval. The postsynaptic neuron receives no external current and is coupled to the presynaptic neuron through a single synapse with unit weight. The outgoing conductance of each neuron is likewise computed with unit weight.

\subsubsection{Input Encoding}
Each input vector $x\in[0,1]^{\ftr}$, where $\ftr$ is the dimensionality of each input vector, is encoded as a constant injected current, with feature $x_i$ determining the current applied to input neuron $i$:
\begin{equation}
    I_{i}=I_{\max}x_i,
    \qquad I_{\max}=10\,\mu\mathrm{A/cm^2}
    \label{eq:encoding_current}
\end{equation}

Because this input is an injected current rather than a synaptic conductance, the synaptic terms are omitted from equations~\eqref{eq_veuler} and~\eqref{eq_vinf}, and the current is added to the numerator of the equilibrium potential:
\begin{equation}
    V_k^\infty
    =\frac{\gna m_k^3 h_k \ena + \gk n_k^4 \ek + \gl \el + I_{k}}
    {\gna m_k^3 h_k + \gk n_k^4 + \gl}
    \label{eq:vinf_current}
\end{equation}

The resulting voltage trajectories are transformed into input gating traces, $r^1=\ks(V^1)$. Since the encoding does not depend on trainable weights, the traces are computed once and reused across epochs. Class labels are represented as one-hot vectors $\mathbf{y}\in\{0,1\}^{\cls}$.

\subsubsection{Learning Task and Network Configuration}
The learning experiment uses the handwritten digits dataset distributed with scikit-learn. Each grayscale image has a resolution of $8\times8$ pixels and is represented by $\ftr=64$ input features belonging to one of $\cls=10$ classes. Training uses five mini-batches of 256 samples containing 1,280 training samples in total. Evaluation is performed on a single mini-batch containing 256 test samples. Each column has a $64$--$32$--$10$ architecture. We compare a network with $\nc=1$ column against one with $\nc=3$ columns. Both configurations are trained for 30 epochs.

\subsection{Intrinsic Neuronal Excitability}
\begin{figure}[t]
    \centering
    \begin{subfigure}[t]{0.3\linewidth}
        \includegraphics[width=\linewidth]{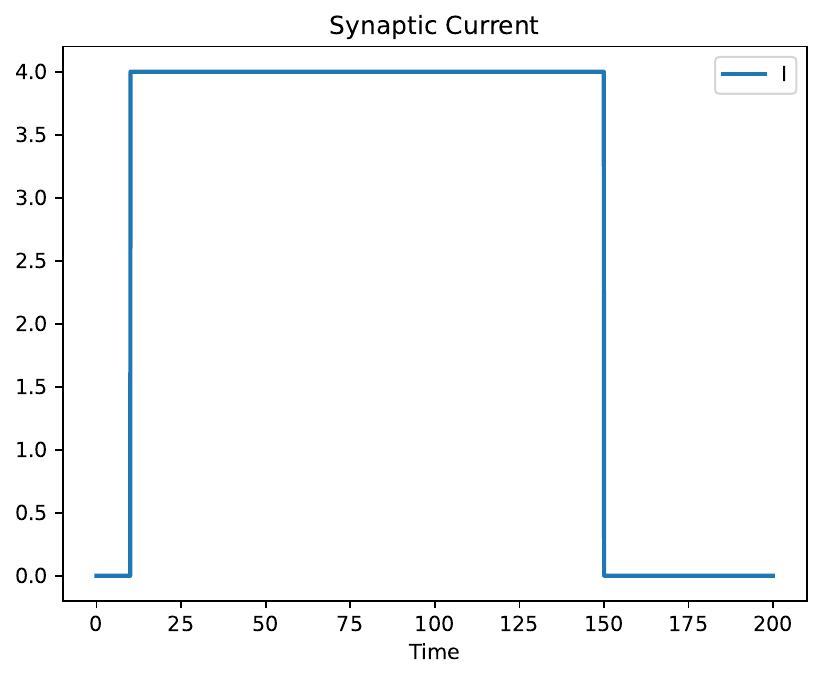}
        \caption{}
        \label{fig:single_i4}
    \end{subfigure}\hfill
    \begin{subfigure}[t]{0.3\linewidth}
        \includegraphics[width=\linewidth]{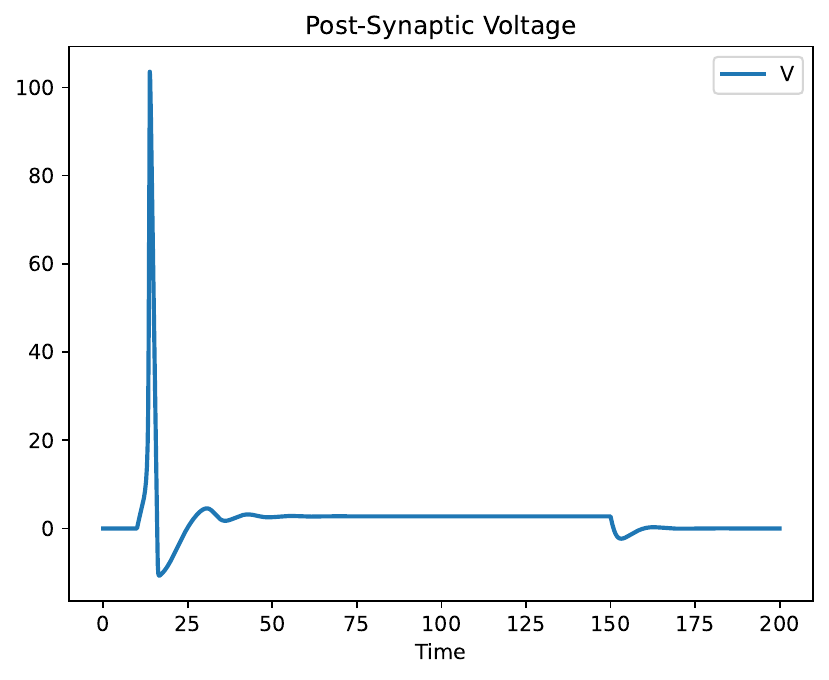}
        \caption{}
        \label{fig:single_v4}
    \end{subfigure}\hfill
    \begin{subfigure}[t]{0.3\linewidth}
        \includegraphics[width=\linewidth]{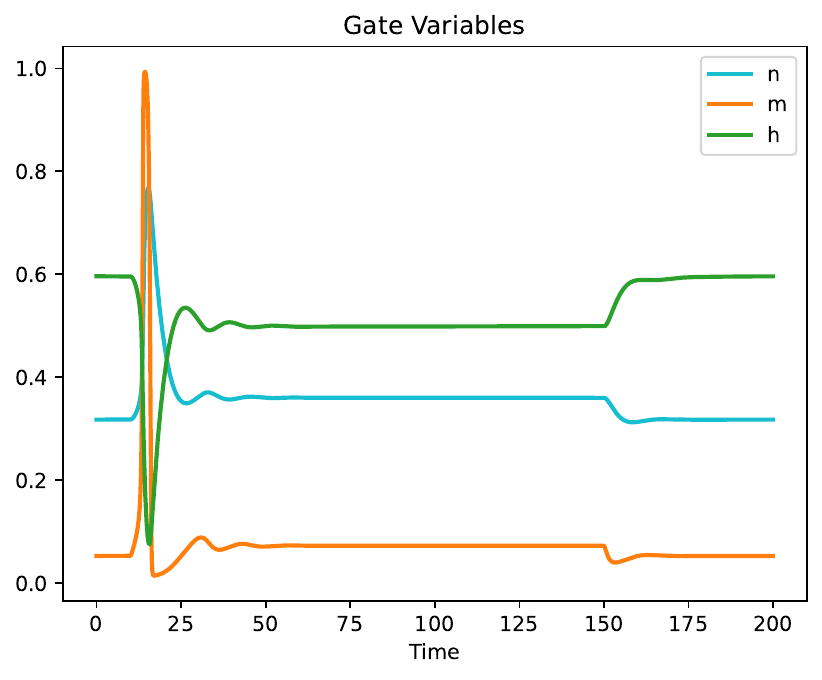}
        \caption{}
        \label{fig:single_gate4}
    \end{subfigure}

    \begin{subfigure}[t]{0.3\linewidth}
        \includegraphics[width=\linewidth]{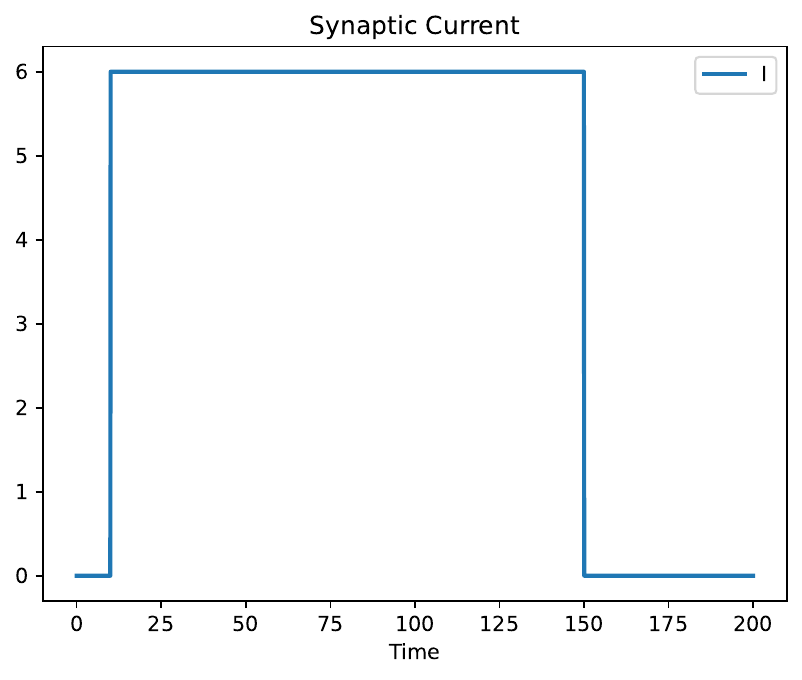}
        \caption{}
        \label{fig:single_i6}
    \end{subfigure}\hfill
    \begin{subfigure}[t]{0.3\linewidth}
        \includegraphics[width=\linewidth]{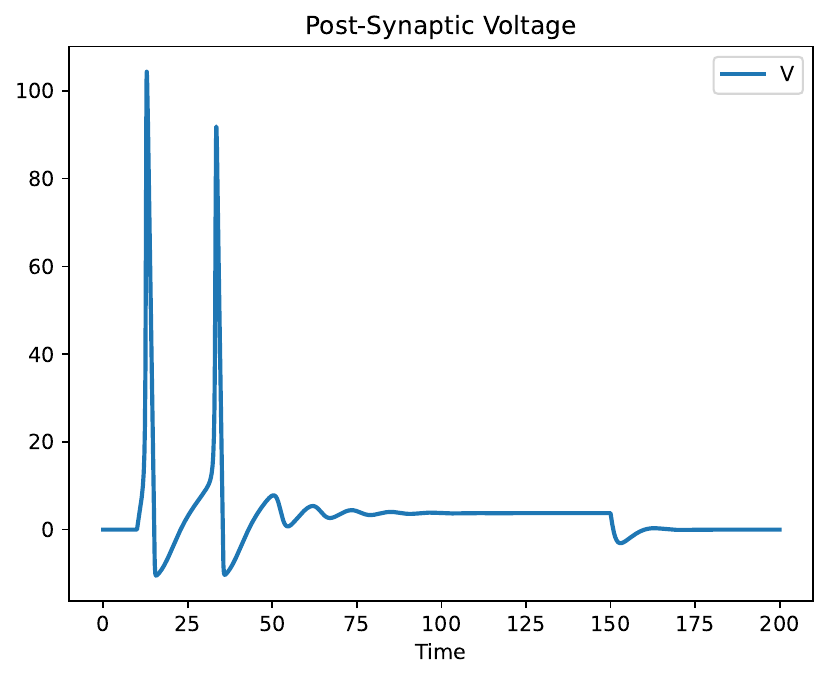}
        \caption{}
        \label{fig:single_v6}
    \end{subfigure}\hfill
    \begin{subfigure}[t]{0.3\linewidth}
        \includegraphics[width=\linewidth]{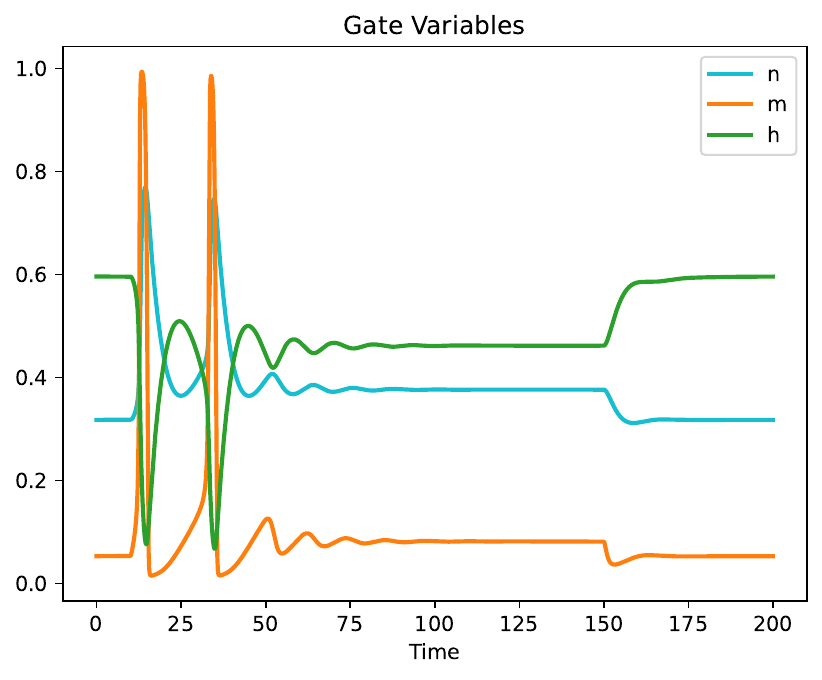}
        \caption{}
        \label{fig:single_gate6}
    \end{subfigure}

    \begin{subfigure}[t]{0.3\linewidth}
        \includegraphics[width=\linewidth]{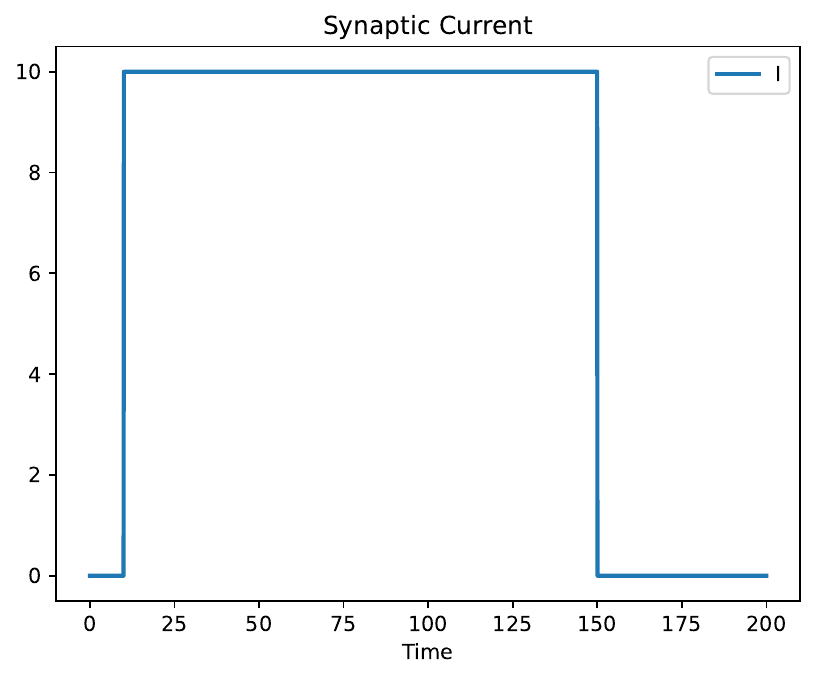}
        \caption{}
        \label{fig:single_i10}
    \end{subfigure}\hfill
    \begin{subfigure}[t]{0.3\linewidth}
        \includegraphics[width=\linewidth]{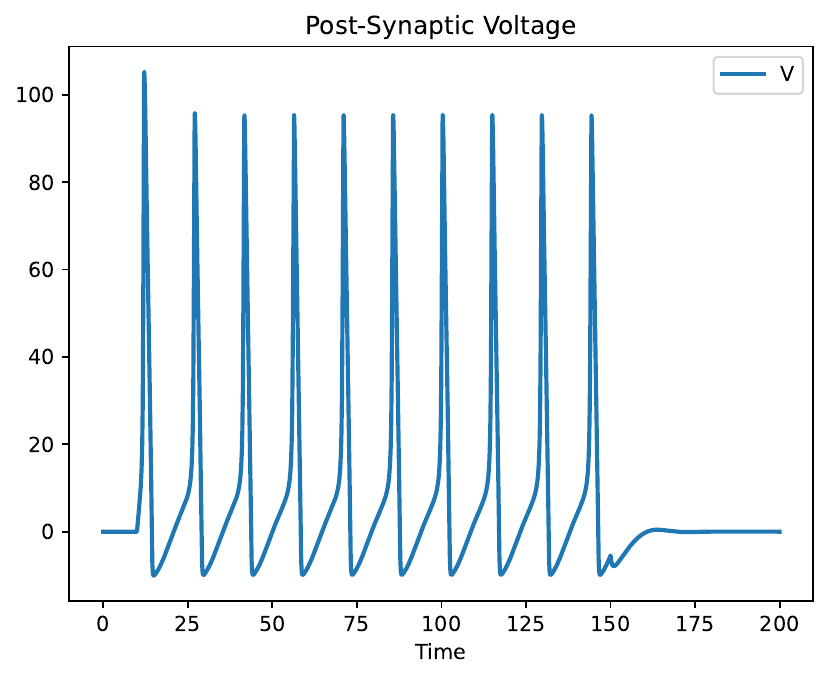}
        \caption{}
        \label{fig:single_v10}
    \end{subfigure}\hfill
    \begin{subfigure}[t]{0.3\linewidth}
        \includegraphics[width=\linewidth]{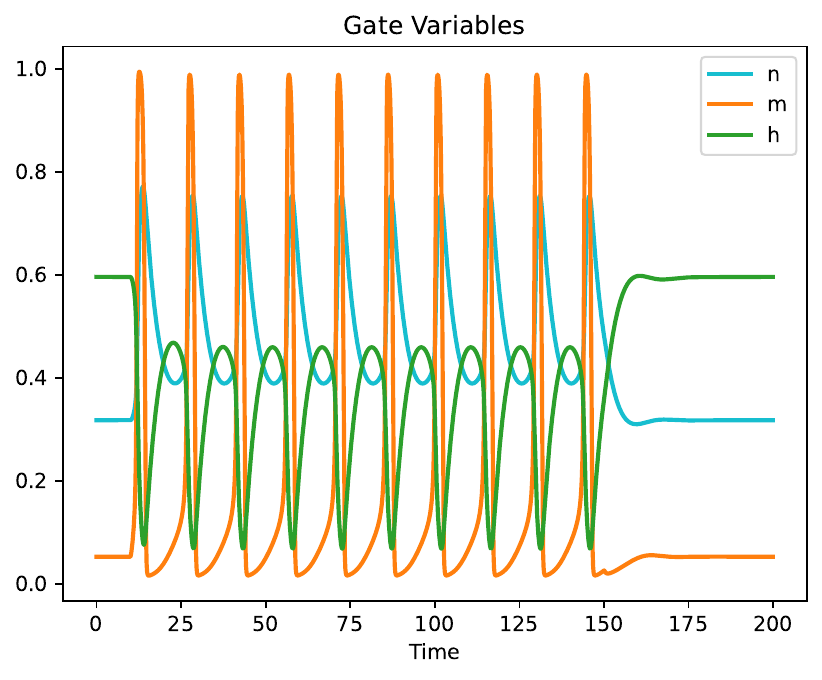}
        \caption{}
        \label{fig:single_gate10}
    \end{subfigure}
    \caption{Responses of a single HH neuron to rectangular current pulses.
    Rows correspond to input amplitudes of $I_{\mathrm{ext}}=4$, $6$, and
    $10\,\mu\mathrm{A/cm^2}$, respectively. The columns show the applied
    current (a), (d) and (g), membrane potential (b), (e) and (h), and neuronal gating variables (c), (f) and (i) for the corresponding input current.}
    \label{fig_expsin}
\end{figure}

Figure~\ref{fig_expsin} presents the neuronal responses of a single neuron. Before the stimulus is applied, the membrane potential remains at its resting value and the gating variables remain at their steady-state values. Increasing the input current produces a clear transition in firing behavior. At $I_{\mathrm{ext}}=4\,\mu\mathrm{A/cm^2}$, the neuron generates a single action potential at stimulus onset and subsequently approaches a depolarized level of approximately $2.7\,\mathrm{mV}$. At $I_{\mathrm{ext}}=6\,\mu\mathrm{A/cm^2}$, it generates two action potentials, after which the voltage oscillations decay towards approximately $3.7\,\mathrm{mV}$. At the highest tested current, $I_{\mathrm{ext}}=10\,\mu\mathrm{A/cm^2}$, the neuron fires repetitively throughout the stimulation period, producing ten spikes with an approximate inter-spike interval of $14.7\,\mathrm{ms}$ and a firing rate of $68\,\mathrm{Hz}$.

The trajectories of the gating variables are consistent with the canonical HH mechanism. Sodium activation, $m$, increases rapidly and supports the regenerative depolarization underlying each action potential. Sodium inactivation, $h$, and potassium activation, $n$, evolve more slowly, contributing to spike termination and membrane repolarization. When the applied current is removed at $150\,\mathrm{ms}$, the membrane undergoes a brief hyperpolarization. The membrane potential and gating variables then relax towards their resting values by the end of the simulation. Taken together, these observations show that the implemented neuron reproduces the qualitative excitability characteristics of the HH model, including the transition from transient to sustained firing as the input current increases.

\subsection{Synaptic Coupling}
The experiment examines the pathway from presynaptic membrane activity to postsynaptic activation. The current delivered to the first neuron, , $I_1$ is used to get the presynaptic membrane potential, $V_1$, which determines transmitter release. The released transmitter drives the receptor variable, which in turn determines the outgoing synaptic conductance, $G_1$, of the presynaptic neuron with unit weight $W=1$. The current delivered to the postsynaptic neuron, , $I_2$, is then used to get postsynaptic membrane potential $V_2$.

\begin{figure}[t]
    \centering
    \begin{subfigure}[t]{0.32\linewidth}
        \includegraphics[width=\linewidth]{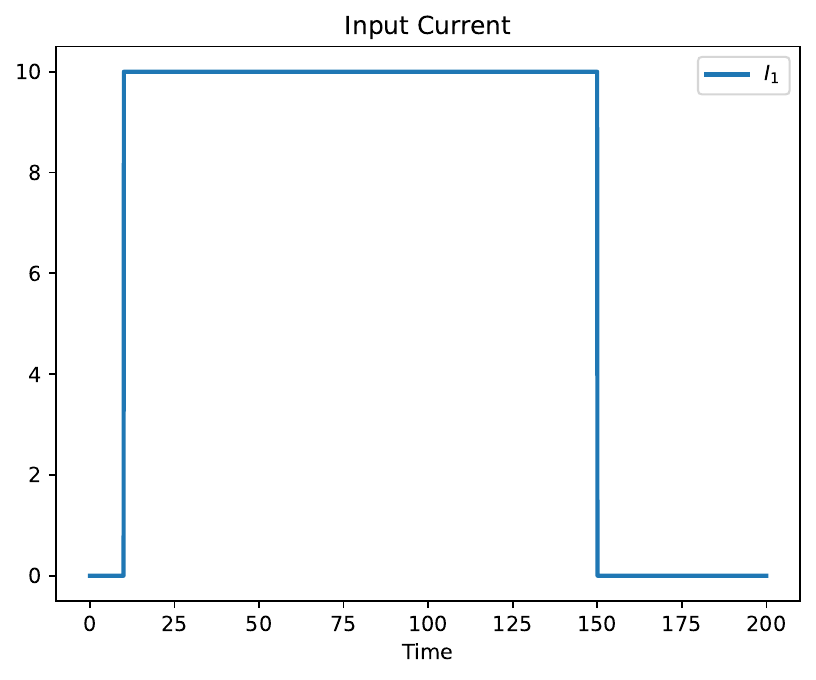}
        \caption{}
        \label{fig_pi1}
    \end{subfigure}\hfill
    \begin{subfigure}[t]{0.32\linewidth}
        \includegraphics[width=\linewidth]{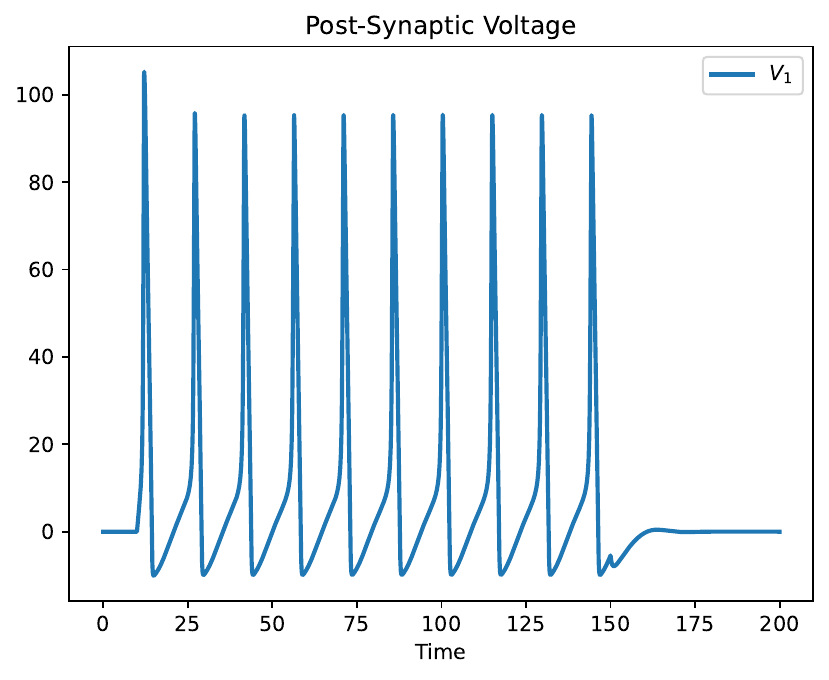}
        \caption{}
        \label{fig_pv1}
    \end{subfigure}\hfill
    \begin{subfigure}[t]{0.32\linewidth}
        \includegraphics[width=\linewidth]{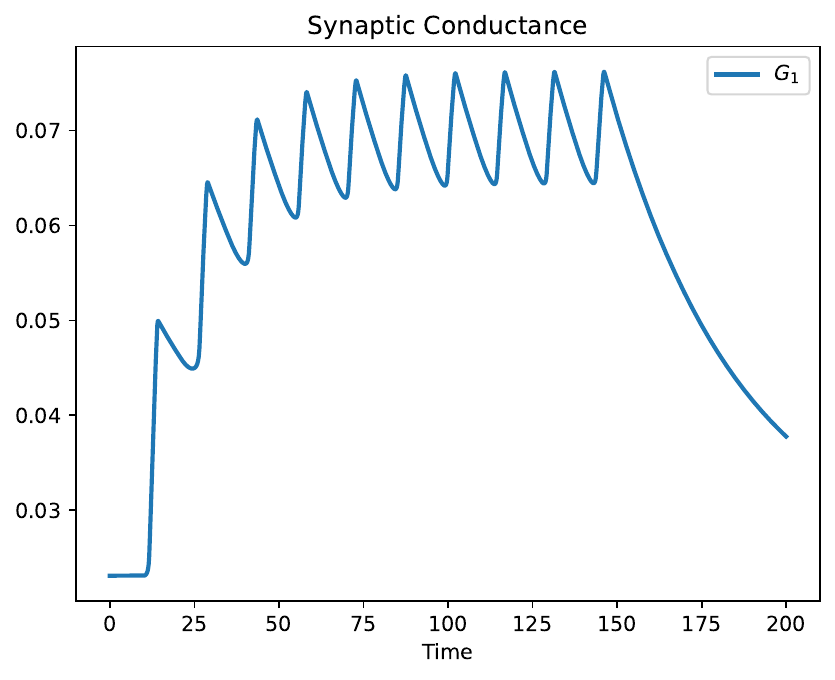}
        \caption{}
        \label{fig_pg1}
    \end{subfigure}

    \vspace{0.5em}

    \begin{subfigure}[t]{0.32\linewidth}
        \includegraphics[width=\linewidth]{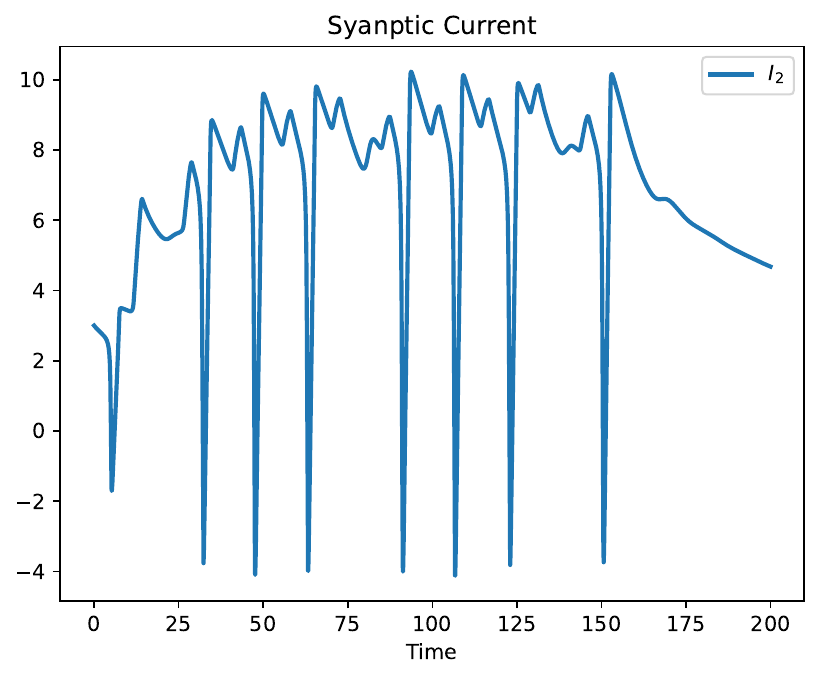}
        \caption{}
        \label{fig_pi2}
    \end{subfigure}\hfill
    \begin{subfigure}[t]{0.32\linewidth}
        \includegraphics[width=\linewidth]{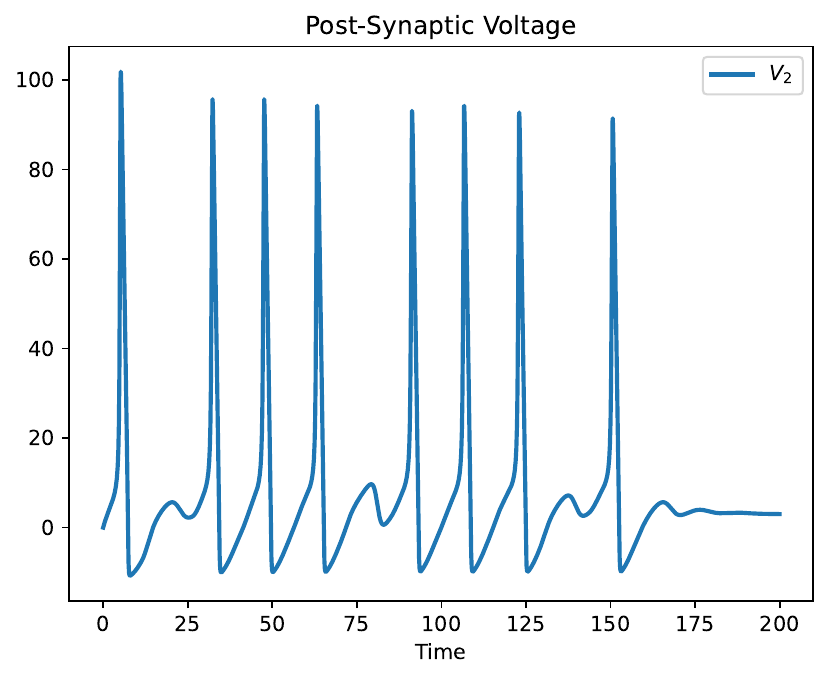}
        \caption{}
        \label{fig_pv2}
    \end{subfigure}\hfill
    \begin{subfigure}[t]{0.32\linewidth}
        \includegraphics[width=\linewidth]{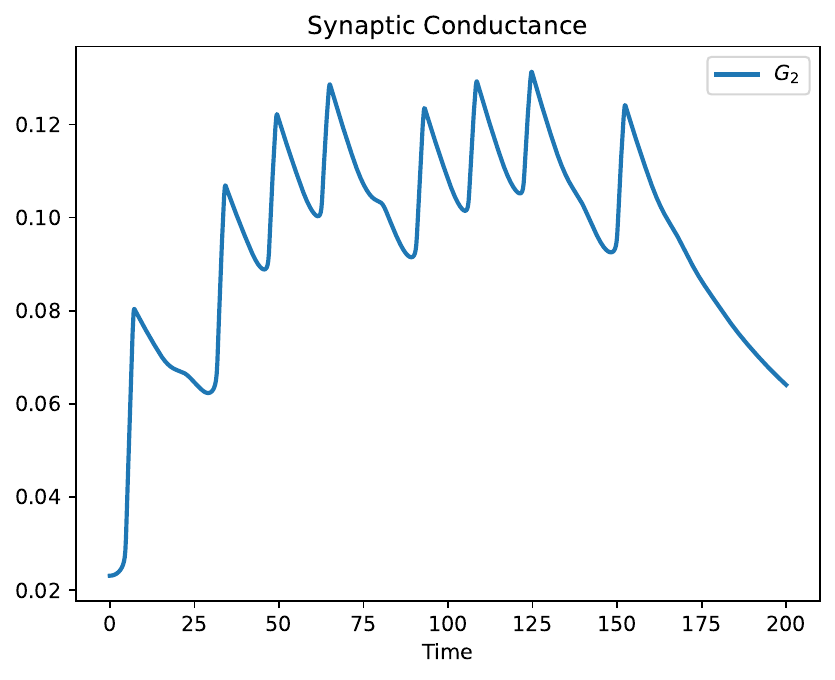}
        \caption{}
        \label{fig_pg2}
    \end{subfigure}
    \caption{Synaptic transmission between a pair of neurons. The top row
    shows the applied input current (a), presynaptic membrane potential (b), and
    presynaptic output conductance (c). The bottom row shows the resulting
    synaptic current (d), postsynaptic membrane potential (e), and postsynaptic
    output conductance (f).}
    \label{fig_exppair}
\end{figure}

During stimulation, the presynaptic neuron generates ten action potentials, as illustrated in figure~\ref{fig_pv1}. Each action potential promotes transmitter release and increases receptor activation. As the receptor variable subsequently decays slowly relative to the inter-spike interval, receptor activation accumulates across successive spikes. Consequently, the resulting conductance varies more smoothly than the presynaptic voltage and reaches approximately $0.076\,\mathrm{mS/cm^2}$, as depicted in figure~\ref{fig_pg1}.

Following stimulus onset, the accumulating presynaptic conductance elicits seven additional postsynaptic spikes, as presented in figure~\ref{fig_pv2}. The transmission is therefore not one-to-one. The synaptic current also depends on the postsynaptic membrane potential through its driving force. It reverses sign during postsynaptic action potentials whenever $V_2$ exceeds $\erev$, as depicted in figure~\ref{fig_pi2}.

Applying the same voltage-to-conductance transformation to the postsynaptic voltage produces the outgoing conductance $g_2$, as illustrated in figure~\ref{fig_pg2}, which can, in turn, provide input to another neuronal population. Throughout this pathway, neuronal and synaptic activity is represented by continuous state variables rather than by thresholded spike events. Gradients can therefore be propagated through the simulated transmission pathway without introducing surrogate-gradient functions.

\subsection{Columnar Learning Dynamics}
\begin{figure}[t]
    \centering
    \begin{subfigure}[t]{0.49\linewidth}
        \centering
        \includegraphics[width=\linewidth]{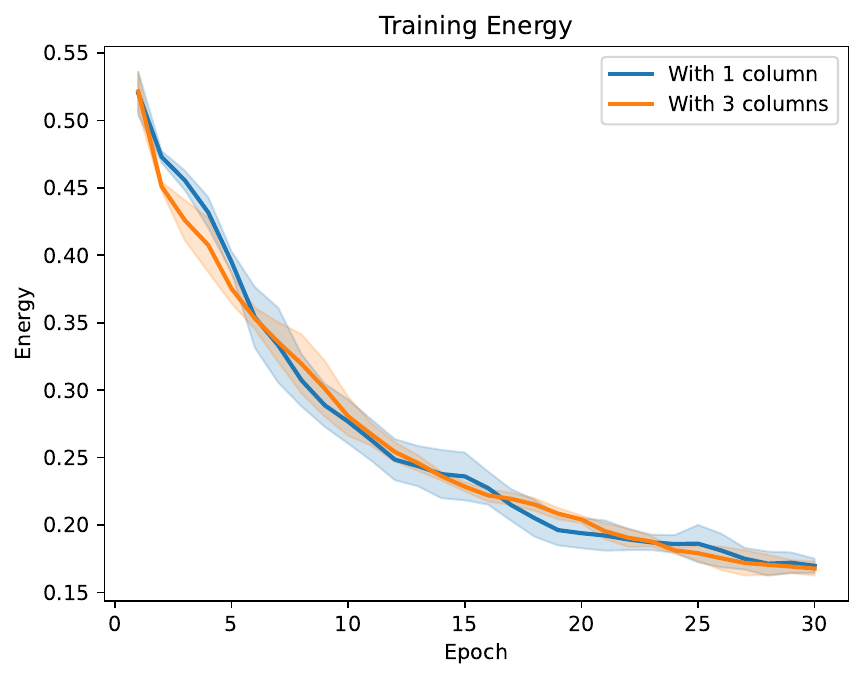}
        \caption{}
        \label{fig_trneng}
    \end{subfigure}\hfill
    \begin{subfigure}[t]{0.49\linewidth}
        \centering
        \includegraphics[width=\linewidth]{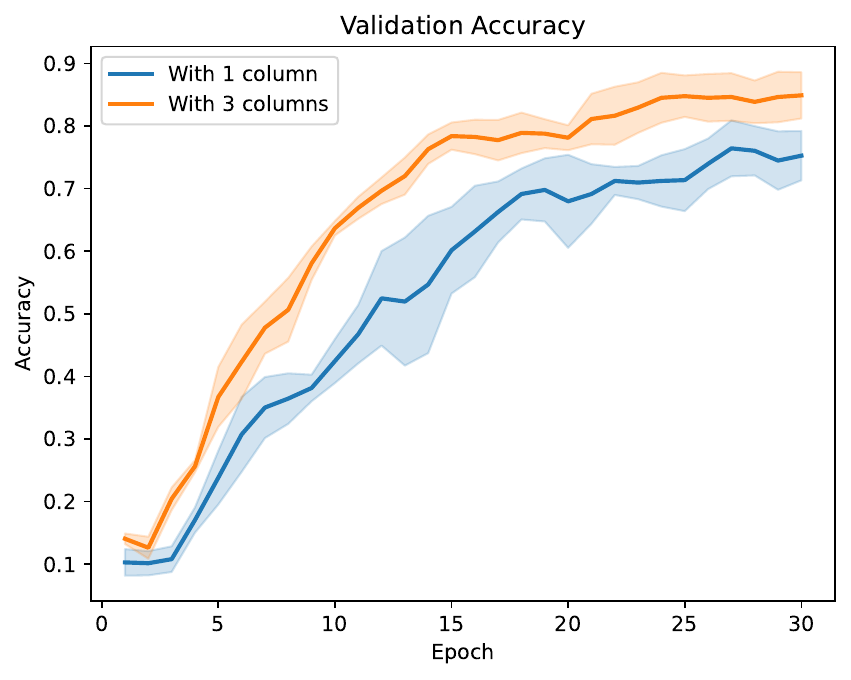}
        \caption{}
        \label{fig_valacc}
    \end{subfigure}
    \caption{Training dynamics over 30 epochs for the one-column and
    three-column networks with (a) prediction energy, and (b) validation accuracy after each epoch. Solid lines show the mean over three independent runs and shaded bands the standard deviation.}
    \label{fig_explearn}
\end{figure}

Each configuration was trained in multiple independent runs with different random initializations. Figure~\ref{fig_explearn} shows the evolution of the output prediction energy and the test accuracy over the 30 training epochs, and Table~\ref{tab_explearn} summarizes the results. The energy curves of the one-column and three-column networks nearly coincide, as illustrated in figure~\ref{fig_trneng}. Both networks reduce the output prediction energy by approximately two thirds. The reduction is not strictly monotonic, since five of the six runs show small upward fluctuations. These results show that the single-step, layer-local learning rule can reduce output prediction error in the presence of temporally evolving HH and synaptic dynamics.

As depicted in figure~\ref{fig_valacc}, the test-accuracy curves, in contrast, are separate. Both networks start close to chance level, but the three-column network improves faster. The mean gap is largest in the middle of training, and it narrows to roughly from epoch 17 onward. To quantify the speed of learning, we define $e_{70}$ as the first epoch at which the test accuracy reaches $70\%$. This takes around $13$ epochs for the three-column network and $21$ epochs for the one-column network. The energy is a regression error on bounded target activities rather than a classification criterion, so configurations with equal energy need not have equal margins between target and non-target activity.

After 30 epochs, the three-column network reaches a test accuracy of $84.90\pm4.53\%$, compared with $75.26\pm4.82\%$ for the one-column network. It is observed from the final accuracies of the individual runs that the weakest three-column run is on par with the strongest one-column run. As the output activities used as logits are bounded in $[0,1]$, the softmax cross-entropy has a well-defined range in this setting. A uniform prediction yields $\ln 10\approx2.303$, and outputs that exactly equal the target activities, $0.5$ for the correct class and $0.1$ for the others, yield $\ln(1+9e^{-0.4})\approx1.95$, which is the lowest value attainable with these targets. Both networks lie within this range at $2.09\pm0.007$ and $2.1\pm0.007$, that is, below the uniform reference and approaching the target-matching floor. The cross-entropy therefore decreases steadily during training for both configurations and confirms that the output activity moves towards the target pattern.

\begin{table}[t]
    \centering
    \caption{Results for the one-column and three-column networks.}
    \label{tab_explearn}
    \small
    \begin{tabular}{c c c c}
        \toprule
        Network & Energy         & Loss           & Accuracy       \\
                & (mean$\pm$std) & (mean$\pm$std) & (mean$\pm$std) \\
        \midrule
        1-Column  & $0.17\pm0.007$  & $2.09\pm0.007$ & $0.753\pm0.048$ \\
        3-Columns & $0.168\pm0.006$ & $2.1\pm0.007$  & $0.849\pm0.045$ \\
        \bottomrule
    \end{tabular}
\end{table}

\subsection{Discussion}
The three experiments provide complementary evidence about the proposed system. The single-neuron experiment shows that the implemented unit reproduces characteristic HH excitability, transitioning from a transient response to sustained firing as the input current increases. The neuron-pair experiment demonstrates conductance-based synaptic transmission. Further, the learning experiment shows that the layer-local rule reduces the feedforward output prediction energy to nearly the same extent and along nearly the same trajectory in the single-column and multi-column networks. The test accuracy of the multi-column network, nevertheless, rises faster and ends higher.

Overall, the findings provide an initial proof of principle for combining HH neuronal dynamics, continuous kinetic synaptic transmission, and layer-local predictive-coding learning within a multi-column architecture. Across several independent runs, both configurations reduce the feedforward output prediction energy by about two-thirds along nearly the same trajectory, while the multi-column configuration reaches a given test accuracy in fewer epochs and ends with a higher mean accuracy. This faster accuracy gain at equal feedforward energy motivates further controlled ablation experiments, with more runs per configuration, to determine the extent to which it arises from inter-column communication rather than from ensemble averaging or increased model capacity.

\section{Conclusion}
\subsection{Principal Observations}
Learning methods for neuromorphic networks often depend on simplified neuron models, surrogate-gradient approximations of the spike threshold, or error signals propagated non-locally through the whole network. The thesis explored an alternative that brings together four elements, i.e., single-compartment Hodgkin-Huxley (HH) neurons for membrane dynamics, Destexhe-type kinetic synapses for transmission, predictive-coding-inspired learning with layer-local prediction energies, and a multi-column architecture inspired by the Thousand Brains Theory. Neurons communicate through continuous receptor-gating variables bounded between zero and one rather than through thresholded spike events. The activity of a population is the time average of its receptor-gating trace, and a learnable weight matrix followed by a softplus transformation maps presynaptic receptor activity to non-negative postsynaptic conductance. The dynamics are integrated with exponential Euler updates, and the weights of each layer are adjusted to reduce the prediction energy of the layer. The gradients are obtained by an adjoint recursion through the discretized neuronal and synaptic dynamics of that layer alone, so no error signal travels across the layer hierarchy. The inspiration from the Thousand Brains Theory is organizational only.

The framework was evaluated at three scales. At the level of the individual neuron, the HH unit reproduced the qualitative excitability expected of the model. In the neuron-pair simulation, the kinetic synapse converted presynaptic voltage into a smooth, bounded conductance that accumulated across successive spikes. At the network level, one-column and three-column networks with a 64--32--10 architecture per column were trained for 30 epochs on the handwritten-digits dataset of scikit-learn. The layer-local rule reduced the output prediction energy by approximately two-thirds in both configurations. Classification accuracy, in contrast, differed between the configurations. The multi-column network reached $84.90 \pm 4.53\%$ against $75.26 \pm 4.82\%$ of the single-column network. This dissociation is compatible with the nature of the energy, which is a regression error on bounded target activities rather than a classification criterion, so equal energy does not imply equal margins between target and non-target activity.

Taken together, the findings provide an initial proof of principle that Hodgkin--Huxley dynamics, kinetic synaptic transmission, layer-local predictive-coding-inspired learning and multi-column organization can be combined in a single trainable framework, and they motivate more controlled investigations of multi-column interaction and of hardware realization.

\subsection{Primary Contributions}
The primary contributions of the study are summarized as follows:
\begin{enumerate}
  \item The study develops a layered neural substrate in which single-compartment Hodgkin--Huxley neurons are coupled through Destexhe-type kinetic synapses. Since information is carried by continuous state variables, the entire transmission pathway is differentiable without a spike-threshold function.

  \item The study formulates a predictive coding inspired rule in which each layer's prediction is the time-averaged receptor-gating activity of the postsynaptic population, obtained by simulating the HH and kinetic-synapse dynamics. No error signal, therefore, propagates across the layer hierarchy. The rule is layer-local rather than fully local, since gradients within a layer are obtained by backpropagation through simulation steps.

  \item The study introduces a multi-column organization in which independently initialized columns receive a shared input and are coupled only through non-negative lateral connections arranged in a directed ring between their output layers. The final prediction is obtained by averaging output activity across time and columns.

  \item The framework is evaluated through single-neuron, neuron-pair, and classification experiments. On the classification task, the one-column and three-column configurations both reduce output prediction energy by approximately two-thirds, while reaching test accuracies of $75.26 \pm 4.82\%$ and $84.90 \pm 4.53\%$, respectively. These results provide initial empirical support for the proposed integration.
\end{enumerate}

\subsection{Possible Extensions}
Several directions emerge from the limitations of the present study:
\begin{itemize}
  \item Computational efficiency and hardware realization remain important challenges. Building on existing implementations of conductance-based HH neurons in neuromorphic silicon circuits~\cite{ind11} and emerging memristive computing architectures~\cite{hua24}, a dedicated neuromorphic computer could be designed around the proposed principles. Such a platform could employ local processing units for neuronal dynamics and predictive learning, interconnected through lateral communication pathways.

  \item Greater computational locality could be achieved by replacing the backward adjoint recursion across the simulation window with forward-mode sensitivities or eligibility-trace approximations, enabling more online weight updates. The complete gradient pathway should also be examined to establish that learning remains free of spike-threshold surrogate gradients.

  \item The neuronal architecture could be extended beyond single-compartment HH units to multi-compartment pyramidal neurons~\citep{poi03} with active dendritic dynamics. Incorporating apical and basal dendrites, dendritic calcium spikes and back-propagating action potentials could provide a richer substrate for hierarchical prediction and integration~\cite{hay11}. The columnar organization could also be expanded through distinct sensory inputs, location-based reference frames, hierarchical or heterarchical connections, and inter-column voting mechanisms inspired by the Thousand Brains Project and its Monty framework~\cite{lea26}.

  \item A formal convergence analysis should also be developed for the proposed learning algorithm, accounting for the nonlinear HH state transitions and approximations in the lateral gradients, building on existing results for incremental predictive coding~\cite{sal24}.

  \item Synaptic realism could be improved by separating excitatory and inhibitory populations with distinct reversal potentials. This would replace unconstrained signed weights passed through a positive softplus and allow inhibition to act as a shunting conductance.
\end{itemize}

\bibliographystyle{plainnat}
\bibliography{reference}

\end{document}